\documentclass[10pt,twocolumn,letterpaper]{article}

\usepackage[pagenumbers]{cvpr} 

\usepackage[T1]{fontenc}

\definecolor{cvprblue}{rgb}{0.21,0.49,0.74}
\usepackage[pagebackref,breaklinks,colorlinks,allcolors=cvprblue]{hyperref}

\usepackage{graphicx}
\newcommand{\mindi}{\textsc{MINDI}}

\usepackage{colortbl}

\def\confName{CVPR}
\def\confYear{2027}

\title{MINDI: The Missing Instance Dimension in Visual Foundation Models}
\author{
  Florent Chiaroni\thanks{CortAIx Labs, Thales, Montreal, QC, Canada.
  Emails: \texttt{florent.chiaroni@thalesgroup.com},
  \texttt{ola.ahmad@thalesgroup.com}.}
  \qquad
  Ola Ahmad\footnotemark[1]
}

\begin{document}
\maketitle
\begin{abstract}


%
%
Modern visual foundation models have demonstrated remarkable semantic 
representation capabilities. Yet, their dense features often lack the 
instance-level discrimination needed to separate individual objects, 
particularly those belonging to the same category. As a result, 
extracting instance-level predictions from frozen backbones commonly 
requires sophisticated task-specific decoders.

We challenge this paradigm with MINDI, a representation-learning framework 
that explicitly 
incorporates category-agnostic instance discrimination into visual 
foundation models while preserving their semantic capabilities. 
By jointly optimizing instance discrimination and semantic knowledge 
distillation, MINDI learns complementary representations within 
a single backbone.

Extensive experiments across six diverse benchmarks (COCO, PASCAL VOC, 
Cityscapes, ADE20K, LVIS, and iSAID) demonstrate improved instance 
separability and successful transfer to unseen categories and visual 
domains, while retaining competitive semantic quality. 
MINDI-L/16 substantially improves instance ARI over the original DINOv3-L/16 by 20.7 points on LVIS novel, whose vocabulary comprises 1,124 categories, 
all unseen during MINDI supervision.
Crucially, the resulting frozen features
support effective instance segmentation through 
a non-parametric procedure, without a learned downstream decoder or gradient-based adaptation.
This direct usability underscores the value of learning instance-discriminative structure within the backbone itself. 
Code will be made publicly available.
\end{abstract}    
\section{Introduction}
\label{sec:intro}

Visual foundation models provide transferable dense representations for
recognizing categories and localizing semantic regions~\cite{oquab2024dinov2,simeoni2025dinov3,cao2026tipsv2,murlabadia2026vjepa21}.
Yet recognizing several objects as cars does not establish which patches
belong to each car. Patches from different objects of the same category can
remain close in feature space, making instance separation difficult even
when category labels are known. We study this gap through common
frozen-feature probes across six datasets. Limited instance separation
persists with oracle semantic masks and instance counts, isolating a
limitation in the structure accessible through simple clustering rather than
in category prediction or count estimation.

Learning representations for object grouping is an established direction.
Discriminative pixel embeddings learn within-instance compactness and
between-instance separation~\cite{debrabandere2017discriminative}, while joint
semantic-instance embeddings and object-centric encoder objectives pursue
complementary forms of object structure~\cite{kerola2021hierarchical,geusen2026objectcentric}.
Our question is more specific: how can an existing foundation backbone
acquire directly accessible instance structure while retaining its pretrained
semantic utility in the same output? This requires examining the backbone
representation itself, rather than allowing a learned downstream decoder
to supply the missing separation.

Category recognition and instance grouping place different demands on feature
geometry. Semantic similarity is useful across objects of the same category,
whereas instance grouping must distinguish those objects. We therefore
investigate explicit coordinate separation as a way to accommodate both
demands. We introduce \textsc{MINDI}, short for \emph{The Missing Instance
Dimension in Visual Foundation Models}, which partitions each final patch
token into complementary semantic and instance subspaces. Distillation from
the frozen source backbone preserves semantic features, while instance-mask
supervision brings patches of the same object together and separates
different objects, including those of the same category. Both subspaces are
available in a single forward pass with unchanged output width; the
training-only distillation projector is discarded. 
We evaluate whether this design preserves semantic utility, 
improves transferable instance separability, 
and makes instance structure directly accessible 
through simple non-parametric probes.

Our contributions are fourfold:
\begin{itemize}
    \item \textbf{Revealing the instance gap.}
    We show that strong semantic features from contemporary visual 
    foundation models~\cite{oquab2024dinov2,simeoni2025dinov3,cao2026tipsv2,murlabadia2026vjepa21} 
    do not consistently translate into same-category instance separation under a simple 
    frozen-feature clustering probe applied across six datasets.

    \item \textbf{Learning complementary representation geometry.} 
    We introduce \textsc{MINDI} to organize semantic distillation and instance contrast in disjoint coordinates of a fixed-width backbone output.
    Controlled ablations show that this organization provides strong instance 
    separability while preserving substantially more semantic utility than
    shared-coordinate training.

    \item \textbf{Transferring instance structure beyond source categories.}
    With COCO instance supervision, we demonstrate transfer across four backbone
    configurations to unseen categories and the aerial-imagery domain.
    MINDI-L/16 substantially improves instance ARI over original DINOv3-L/16
    by 20.7 points
    on LVIS novel, whose vocabulary comprises 1,124 categories, 100\% unseen
    in COCO instance supervision.

    \item \textbf{Demonstrating directly usable instance structure.}
    We show that semantic prototypes estimated from labeled support patches
    and standard clustering suffice to obtain instance masks from frozen
    MINDI features. This demonstrates that object separation is accessible
    in the representation itself, without a learned downstream decoder or
    gradient-based adaptation.
\end{itemize}

\section{Related Work}
\label{sec:related_work}

\paragraph{Dense Foundation Representations and Preservation.} 
DINO, DINOv2, and DINOv3 provide transferable patch representations through
self-supervised learning~\cite{caron2021dino,oquab2024dinov2,simeoni2025dinov3}.
TIPSv2 strengthens patch--text alignment in vision--language
pretraining~\cite{cao2026tipsv2}, while V-JEPA~2.1 improves spatial and temporal
features through dense predictive supervision and joint image--video
training~\cite{murlabadia2026vjepa21}.  Its non-parametric video-object
segmentation evaluation measures temporal mask propagation, a complementary
property to separating co-occurring instances in one image.  NeCo and DIP
further adapt pretrained encoders through patch-neighbor consistency and
pseudo in-context tasks, respectively~\cite{pariza2025neco,sirko2025dip}.
Object-DINO also exposes object cues distributed across attention-head
interactions in frozen transformers~\cite{rawlekar2026objectdino}.  Together,
these works establish substantial object structure in foundation features;
MINDI studies its accessibility through direct instance clustering.

Preserving existing capabilities during further training is equally relevant.
DINOv3 anchors patch-similarity Gram matrices to an earlier teacher to limit
dense-feature degradation~\cite{simeoni2025dinov3}.  AM-RADIO, RADIOv2.5, and
UNIC consolidate complementary pretrained capabilities through feature
distillation~\cite{ranzinger2024radio,heinrich2025radio25,sariyildiz2024unic};
UNIC uses expendable projectors, while PHI-S studies feature normalization and
distillation losses, including cosine--MSE
combinations~\cite{ranzinger2024phis}. MINDI instead constrains a designated semantic subspace through distillation while instance supervision shapes the complementary coordinates.

\paragraph{Instance- and Object-Aware Representation Learning.} 
Supervised contrastive learning separates semantic classes but does not
preserve object identity within a class~\cite{khosla2020supervised}. Dense
instance embeddings instead attract pixels within objects and separate those
across objects~\cite{debrabandere2017discriminative}. Recurrent Pixel Embedding
combines hyperspherical embeddings with mean-shift
grouping~\cite{kong2018recurrent}, Spatial Embeddings predicts offsets and
clustering bandwidths~\cite{neven2019spatial}, and Hierarchical Lov\'asz
Embeddings jointly encode semantic and instance
membership~\cite{kerola2021hierarchical}.

Slot Attention represents objects through latent
slots~\cite{locatello2020slot}. DINOSAUR reconstructs frozen features through
slots~\cite{seitzer2023dinosaur}, FT-DINOSAUR fine-tunes the encoder and
evaluates cross-dataset object-discovery transfer~\cite{didolkar2025ftdinosaur},
CTRL-O and CODA add language control and slot--image alignment
respectively~\cite{didolkar2025ctrlo,nguyen2026coda}, and OCEBO introduces slot
biases into encoder pretraining~\cite{djukic2025ocebo}. Encoder objectives also
exploit mask-pooled regions, semantic groups, and cross-image matches
~\cite{henaff2021detcon,wen2022slotcon,lebailly2024cribo}; masked region
reconstruction and object grouping~\cite{nguyen2024rmae,wen2025slotmim}; or
motion-derived pseudo-instances~\cite{li2026motion}. Unlike slot-based
interfaces, MINDI exposes dense instance features without retaining a learned
slot module.

The closest work, Object-centric LeJEPA~\cite{geusen2026objectcentric}, likewise
uses instance masks, within-image patch contrast with same-category negatives,
and clustering of frozen features. It pretrains semantic object representations
and instance-aware patch features through separate projections. MINDI instead
adapts an existing foundation model, assigns semantic and instance information
to disjoint coordinates of its fixed-width patch output, and distills the
source teacher into the semantic coordinates. Both subspaces remain directly
accessible after the training projector is removed.

\paragraph{From Visual Representations to Instance Masks.} 
Mask2Former learns mask prediction through masked
attention~\cite{cheng2022mask2former}; EoMT integrates segmentation queries
into a plain ViT~\cite{kerssies2025eomt}.  Gen2Seg fine-tunes generative models
with an instance-coloring objective and demonstrates transfer beyond its
supervised categories and domains~\cite{khangaonkar2025gen2seg}.  These systems
learn mask prediction, whereas MINDI evaluates object grouping directly from
frozen patch features.

Pretrained features also support object extraction with limited additional
learning.  LOST uses patch correlations~\cite{simeoni2021lost}, while TokenCut
and Deep Spectral Methods partition feature-affinity
graphs~\cite{wang2022tokencut,melaskyriazi2022spectral}.  FOUND learns from
background cues~\cite{simeoni2023found}, and MaskCut generates multiple masks
for CutLER's detector training~\cite{wang2023cutler}.  U2Seg and CUPS use
pseudo-label training for unsupervised panoptic
segmentation~\cite{niu2024u2seg,hahn2025cups}.  INSID3 performs in-context
segmentation directly with frozen DINOv3 features~\cite{cuttano2026insid3}.
MINDI uses COCO masks during backbone adaptation; its downstream readout alone
is gradient-descent-free.  Applying the same non-parametric probe to frozen
encoders controls downstream learned capacity, while architecture, feature
resolution, and pretraining supervision remain relevant comparison factors.

\section{Method}
\label{sec:method}

\begin{figure*}[t]
    \centering
    \includegraphics[width=0.96\textwidth]{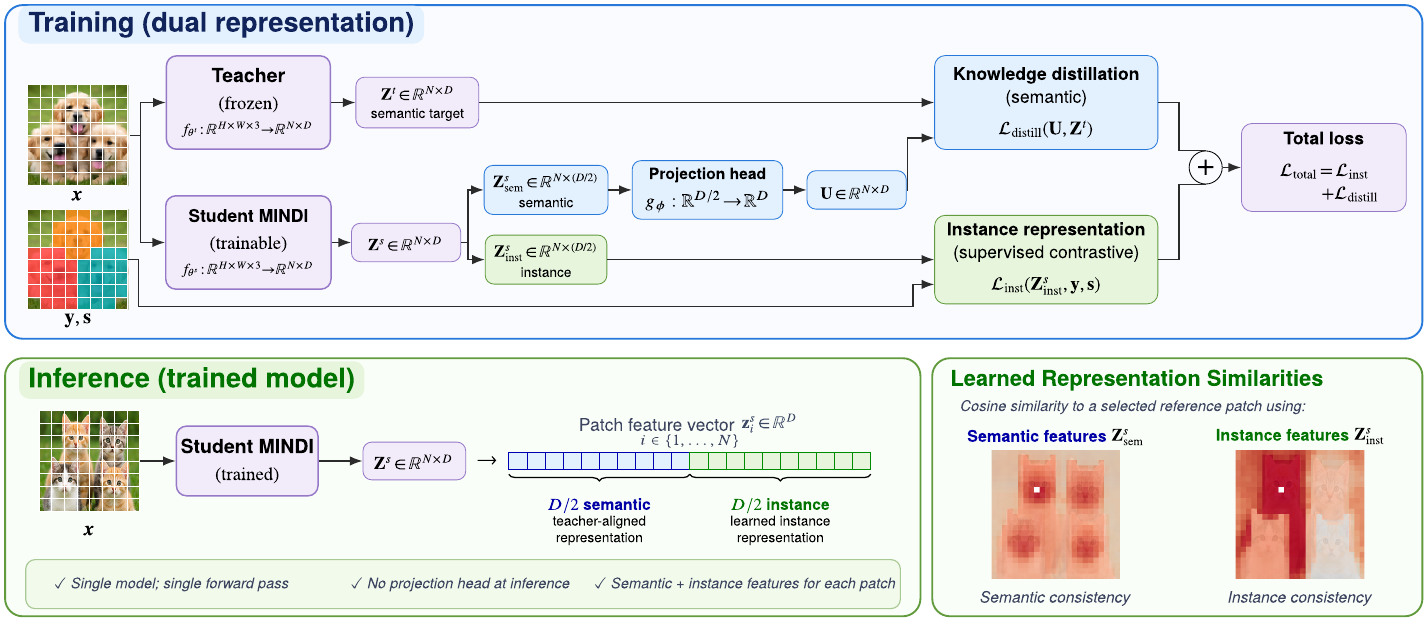}
    \caption{\textbf{Overview of MINDI.} During training, a frozen pretrained teacher distills semantic knowledge into one half of the fixed-width student output through a training-only projection head, while supervised contrastive learning shapes the complementary instance subspace. At inference, the projection head is discarded and a single student forward pass exposes both representations. The bottom-right panel shows cosine-similarity maps for a selected reference patch, illustrating category-level consistency in the semantic subspace and object-level consistency in the instance subspace.}
    \label{fig:dual_representation}
\end{figure*}

\subsection{Problem Formulation}
\label{sec:problem_formulation}

Given an image $\mathbf{x}\in\mathbb{R}^{H\times W\times3}$, a student backbone
$f_{\theta^s}$ produces $N$ patch embeddings
$\mathbf Z^s=f_{\theta^s}(\mathbf{x})\in\mathbb{R}^{N\times D}$, whose $i$th
row is $(\mathbf z_i^s)^\top$. Superscripts $s$ and $t$ denote student and
teacher, respectively. For annotated object patches, $s_i$ and $y_i$ denote semantic
class and instance identity. We seek frozen features that preserve pretrained
semantic utility while grouping patches by object and separating distinct
objects, including those of the same class.

\subsection{Instance-Aware Representation Learning}
\label{sec:dual_representation}

We initialize a student $f_{\theta^s}$ and a frozen teacher $f_{\theta^t}$ from the
same pretrained backbone, as shown in Fig.~\ref{fig:dual_representation}. The
student is optimized jointly for instance discrimination and semantic
preservation. Its fixed-width patch representation is divided along the channel axis,
$\mathbf Z^s=[\mathbf Z_{\mathrm{sem}}^s\Vert
\mathbf Z_{\mathrm{inst}}^s]$, where $\Vert$ denotes concatenation and each
subspace has dimension $D/2$. The objectives act on disjoint output
coordinates while jointly updating the shared backbone, encouraging
complementary specialization within a fixed feature width.
MINDI changes the organization of supervision rather than the backbone
architecture or output dimensionality.

\paragraph{Instance-discriminative objective.}
Our category-aware sampler increases the frequency of images containing
multiple instances of the same category. Each patch is assigned to the
individually annotated (non-crowd) instance with greatest mask coverage when
that coverage reaches $q$; background and lower-purity patches are excluded.
We uniformly sample at most $M$ patches per instance and retain images with at
least two instances, each represented by at least two patches.

Let $\mathcal V$ be the sampled patch indices in one image. For anchor $i$,
positives $\mathcal P(i)=\{j\in\mathcal V\setminus\{i\}\mid y_j=y_i\}$
belong to the same instance, and negatives
$\mathcal N(i)=\{j\in\mathcal V\mid y_j\ne y_i\}$ belong to other
instances, including those of the same semantic class.
We normalize only the instance coordinates,
$\widehat{\mathbf z}_{i,\mathrm{inst}}^s=
\mathbf z_{i,\mathrm{inst}}^s/\|\mathbf z_{i,\mathrm{inst}}^s\|_2$, and define
$\operatorname{sim}(i,j)=
(\widehat{\mathbf z}_{i,\mathrm{inst}}^s)^\top
\widehat{\mathbf z}_{j,\mathrm{inst}}^s$. We use the supervised contrastive loss

\begin{equation}
\begin{aligned}
\mathcal{L}_{\mathrm{inst}}
={}&-\frac{1}{|\mathcal A|}\sum_{i\in\mathcal A}
     \frac{1}{|\mathcal P(i)|}
     \sum_{p\in\mathcal P(i)} \\
&\log
\frac{\exp\!\left(\operatorname{sim}(i,p)/\tau\right)}
{\displaystyle\sum_{a\in\mathcal P(i)\cup\mathcal N(i)}
 w_{ia}\exp\!\left(\operatorname{sim}(i,a)/\tau\right)},
\end{aligned}
\label{eq:instance_loss}
\end{equation}
where $\mathcal A\subseteq\mathcal V$ contains anchors with at least one
positive and $\tau$ is the temperature. Pair weights emphasize same-category
negatives:
\begin{equation}
  w_{ia}=\begin{cases}
    \rho, & s_i=s_a\ \text{and}\ y_i\ne y_a,\\
    1, & \text{otherwise}
  \end{cases},
\end{equation}
with $\rho>1$ controlling this emphasis. All contrastive pairs remain within
one image. Emphasizing same-category negatives encourages instance grouping
beyond semantic identity.

\paragraph{Semantic knowledge distillation.}
Instance supervision may distort the pretrained semantic space. We therefore
distill the frozen teacher features $\mathbf Z^t=f_{\theta^t}(\mathbf x)$ into
the designated student semantic features $\mathbf Z_{\mathrm{sem}}^s$. A
trainable projection $g_\phi:\mathbb R^{D/2}\to\mathbb R^D$ maps this
lower-dimensional subspace to the teacher feature space. Our nominal
$g_\phi$ is linear; we ablate an MLP with LayerNorm. 

Following prior feature-distillation objectives, we combine MSE with cosine
alignment~\cite{ranzinger2024phis}. MSE constrains
feature values, while cosine alignment explicitly constrains direction.
For teacher patch $\mathbf t_i=\mathbf z_i^t$ and projected student
patch $\mathbf u_i=g_\phi(\mathbf z_{i,\mathrm{sem}}^s)$, let
$\mathbf U=[\mathbf u_1,\ldots,\mathbf u_N]^\top\in\mathbb R^{N\times D}$
collect the projected features. We define

\begin{equation}
\begin{aligned}
\mathcal L_{\mathrm{distill}}={}&
\frac{1}{ND}
\sum_{i=1}^{N}\|\mathbf u_i-\mathbf t_i\|_2^2 \\
&+\frac{1}{N}\sum_{i=1}^{N}
\left(1-\frac{\mathbf u_i^\top\mathbf t_i}
{\|\mathbf u_i\|_2\|\mathbf t_i\|_2}\right).
\end{aligned}
\label{eq:distill_loss}
\end{equation}
MSE uses the projected student and teacher features without $\ell_2$
normalization; cosine alignment
normalizes them internally. In the nominal configuration, the same eligible
images contribute both objectives, while all $N$ patches in each selected
image contribute to distillation, including patches excluded from instance
supervision.
Sec.~\ref{sec:exp-ablations} tests alternative losses and projectors. The
complete training objective is

\begin{equation}
    \mathcal L_{\mathrm{total}}=
    \mathcal L_{\mathrm{inst}}+\mathcal L_{\mathrm{distill}}.
    \label{eq:total_loss}
\end{equation}
Each objective is averaged over its eligible images and the two are summed
without additional loss weighting. Only $f_{\theta^s}$ and $g_\phi$ are
optimized. After training, we freeze the student and discard $g_\phi$;
both subspaces are available in one forward pass without a retained
projection head.

\subsection{Non-parametric Instance Segmentation from Frozen Features}
\label{sec:downstream_segmentation}

With the trained backbone frozen, we obtain instance masks through four
gradient-descent-free steps: estimate semantic prototypes from labeled
support patches, predict semantic masks, select an instance count, and form
instance masks from the selected clustering partition. This procedure probes
the learned representations without downstream gradient-based adaptation.

\paragraph{1. Estimate semantic prototypes.}
We use labeled images from the target training or support split and fix all
prototype statistics before evaluation. For both support and query patches,
we normalize the semantic descriptor as
$\mathbf h_i=\mathbf z_{i,\mathrm{sem}}^s/\|\mathbf z_{i,\mathrm{sem}}^s\|_2$.
For each class $c$, let $\mathcal S_c$ contain the normalized support
descriptors assigned to that class. We estimate the mean and coordinate-wise
variance in closed form:
\begin{equation}
\begin{aligned}
  \boldsymbol\mu_c&=\frac{1}{|\mathcal S_c|}
  \sum_{\mathbf h\in\mathcal S_c}\mathbf h,\\
  \boldsymbol\sigma_c^2&=\frac{1}{|\mathcal S_c|}
  \sum_{\mathbf h\in\mathcal S_c}
  (\mathbf h-\boldsymbol\mu_c)^{\odot 2},
\end{aligned}
\end{equation}
where $\odot 2$ denotes coordinate-wise squaring. Support annotations are
mapped to the feature grid before accumulating these statistics. Background
is represented by an additional prototype when defined by the dataset;
classes without support patches are excluded from classification.

\paragraph{2. Predict semantic masks.}
\label{sec:semantic_mask_generation}
Each target patch is assigned to the class with minimum squared diagonal
Mahalanobis distance in the semantic subspace:
\begin{equation}
  \widehat s_i=\arg\min_c d_{ic},\qquad
  d_{ic}=\sum_{r=1}^{D/2}
  \frac{(h_{ir}-\mu_{cr})^2}
       {\sigma_{cr}^2+\epsilon}.
\end{equation}
Here $\epsilon=10^{-4}$ regularizes the diagonal variance estimates.
The predicted \textit{thing}-class masks define the foreground patches eligible for
instance grouping. \textit{Stuff} regions retain their semantic labels without
instance decomposition.

\paragraph{3. Estimate the instance count.}
\label{sec:cluster_number}
We $\ell_2$-normalize the foreground instance features and fit one $K$-means
partition for each candidate count. A fixed within-cluster dispersion or
cluster-validity criterion selects $\widehat K$ from this shared candidate
bank. Selection operates independently in each image, either jointly over all
predicted \textit{thing} patches or within each predicted class
mask.\footnote{The supplementary material provides candidate ranges,
selection criteria, fallback rules, and complete count-selection diagnostics
under oracle and predicted semantic masks.}

\paragraph{4. Form instance masks.}
\label{sec:instance_clustering}
We retain the $\widehat K$-cluster partition from step 3. In the joint setting,
each cluster receives the majority predicted semantic label of its patches;
in the per-class setting, the semantic label is inherited from the mask.
Cluster assignments define instance masks on the patch grid. For panoptic
segmentation, these \textit{thing} instances are combined with the predicted \textit{stuff}
regions.

Oracle masks and oracle $K$ are used only in diagnostic
probes to isolate representation quality; fully predicted segmentation uses
the semantic masks from step 2 and the count selected in step 3.

%

\providecommand{\mindi}{\textsc{MINDI}}
\providecommand{\simresult}[1]{\textcolor{red}{#1}}
\providecommand{\todoresult}{\textcolor{red}{TBD}}
\providecommand{\cmark}{\textcolor{black}{\ensuremath{\bullet}}}
\providecommand{\mindirow}{\rowcolor{black!6}}

\newcommand{\qualplaceholder}[1]{%
  \begingroup
  \setlength{\fboxsep}{0pt}%
  \fbox{\colorbox{black!4}{%
    \parbox[c][0.105\textwidth][c]{0.145\textwidth}{%
      \centering\scriptsize\color{black!55}#1}}}%
  \endgroup}

\setlength{\textfloatsep}{10pt plus 2pt minus 2pt}

\section{Experiments}
\label{sec:experiments}

We evaluate whether MINDI preserves semantic utility, improves instance
separation across categories and domains, and exposes this structure through
simple gradient-free grouping. Frozen-feature probes and controlled ablations
isolate representation quality from learned decoder capacity and
dataset-specific fine-tuning.

\subsection{Experimental protocol}
\label{sec:exp-protocol}

\paragraph{Training and evaluation domains.}
We train all MINDI backbones with COCO instance annotations
\cite{lin2014coco}, freeze them, and evaluate on COCO, Pascal VOC
\cite{everingham2015pascal}, Cityscapes \cite{cordts2016cityscapes}, ADE20K
\cite{zhou2017ade20k}, LVIS \cite{gupta2019lvis}, and iSAID
\cite{zamir2019isaid}. ``Unseen'' denotes categories absent from COCO instance
supervision, not necessarily from foundation-model pretraining. We evaluate
the 1,124 LVIS-novel categories after excluding every validation image present
in COCO train2017, all 100 ADE20K instance categories (74 absent from COCO),
and iSAID over ten 20-shot episodes on 653 fixed tiles containing touching
vehicles. Complete LVIS results and ADE20K results restricted to the 74
COCO-unseen categories are reported in the supplement.

\paragraph{Frozen semantic probe.}
For every category, we average support-patch features to form a prototype and
assign each validation patch to its nearest prototype.  We report foreground
mean intersection-over-union, denoted mIoU, excluding background. Unless stated
otherwise, distances use a diagonal Mahalanobis metric, which normalizes each
coordinate by its support-set variance. Comparisons with cosine and Euclidean
distances are reported in the supplementary material. We compute prototype statistics in closed form, without gradient-based classifier training.

\paragraph{Frozen instance probe.}
Given a semantic mask for the query image and an instance count $K$, we apply
per-class $K$-means directly to patch features.  Oracle semantic masks and oracle $K$
isolate the representation from upstream semantic and counting errors.  We
report adjusted Rand index, denoted ARI, macro-averaged over image/category
groups with at least two instances. T-ARI restricts evaluation to groups
containing a same-class touching pair; these are the cases for which semantic
features are least likely to be sufficient.\footnote{Hungarian-matched
instance mIoU, denoted m-mIoU, including its touching-instance restriction, is
reported in the supplementary material.} For the end-to-end representation
probe, we replace oracle masks with prototype predictions and estimate $K$
without learning.

\paragraph{Baselines and implementation.}
We compare each frozen DINOv2 or DINOv3 backbone with its MINDI counterpart
and include TIPSv2 and V-JEPA~2.1 as external representation baselines. Unless
specified otherwise, the category-aware sampler draws $70\%$ of images from
the same-category multi-instance subset and $30\%$ from other multi-instance
images. We use $q=0.8$, $M=32$, $\tau=0.1$, and $\rho=3$. Support construction,
resizing, and clustering settings are identical within every original/MINDI
pair; all scores are percentages.

\subsection{Preserving semantic knowledge}
\label{sec:semantic-preservation}

Table~\ref{tab:semantic-preservation-compact} applies the same frozen
prototype classifier to every representation. Paired comparisons isolate the
effect of MINDI training, whereas TIPSv2 and V-JEPA~2.1 provide external
references. MINDI-L/16 improves semantic mIoU on COCO and Pascal VOC and
remains within $1.5$ points on Cityscapes and ADE20K, while the larger LVIS
and iSAID decreases reveal a domain-dependent preservation trade-off.

\begin{table}[t]
  \centering
  \caption{\textbf{Frozen patch-level semantic segmentation with diagonal-Mahalanobis
  prototypes.} Values are foreground mIoU. The headline MINDI-L/16 preservation
  row reports
  $100\!\times\!\mathrm{mIoU}_{\textsc{MINDI}}/
  \mathrm{mIoU}_{\text{original}}$; values above $100\%$ denote improvement.
  All entries are measured; bold denotes the better score within each
  original-DINO/MINDI pair.}
  \label{tab:semantic-preservation-compact}
  \setlength{\tabcolsep}{3.2pt}
  \resizebox{\columnwidth}{!}{%
  \begin{tabular}{@{}lcccccc@{}}
    \toprule
    Representation & COCO & VOC & City. & ADE & LVIS-N & iSAID \\
    \midrule
    TIPSv2-B/14~\cite{cao2026tipsv2} & 46.5 & 65.9 & 49.6 & 39.1 & 13.2 & 43.1 \\
    V-JEPA~2.1-B/16~\cite{murlabadia2026vjepa21} & 24.6 & 33.2 & 34.5 & 22.3 & 4.2 & 21.2 \\
    \addlinespace[1pt]
    DINOv2-B/14~\cite{oquab2024dinov2} & 42.3 & \textbf{63.8} & 51.2 & \textbf{33.1} & \textbf{9.5} & \textbf{40.1} \\
    \mindirow \mindi{}-B/14 & \textbf{42.7} & 62.2 & \textbf{51.9} & 32.3 & 8.2 & 36.8 \\
    \addlinespace[1pt]
    DINOv3-S/16~\cite{simeoni2025dinov3} & \textbf{46.2} & \textbf{69.9} & \textbf{55.8} & \textbf{36.1} & \textbf{11.2} & \textbf{42.6} \\
    \mindirow \mindi{}-S/16 & 44.0 & 66.4 & 48.4 & 31.7 & 7.4 & 33.1 \\
    \addlinespace[1pt]
    DINOv3-B/16~\cite{simeoni2025dinov3} & \textbf{53.9} & \textbf{74.7} & \textbf{65.8} & \textbf{41.9} & \textbf{15.1} & \textbf{48.2} \\
    \mindirow \mindi{}-B/16 & 51.9 & 69.5 & 55.6 & 37.4 & 10.1 & 33.2 \\
    \addlinespace[1pt]
    DINOv3-L/16~\cite{simeoni2025dinov3} & 56.8 & 75.8 & \textbf{68.3} & \textbf{43.8} & \textbf{18.8} & \textbf{58.4} \\
    \mindirow \mindi{}-L/16 & \textbf{58.8} & \textbf{78.4} & 67.6 & 42.3 & 15.9 & 46.8 \\
    \mindirow \quad \emph{Preserv. (\%)} & 103.5 & 103.4 & 99.0 & 96.6 & 84.7 & 80.1 \\
    \bottomrule
  \end{tabular}}
\end{table}

These results establish that the subsequent instance gains do not arise from
discarding semantic structure, although semantic preservation remains
domain-dependent.

\subsection{Category-agnostic instance structure}
\label{sec:instance-structure}

\begin{figure*}[!t]
  \centering
  \includegraphics[width=\textwidth]{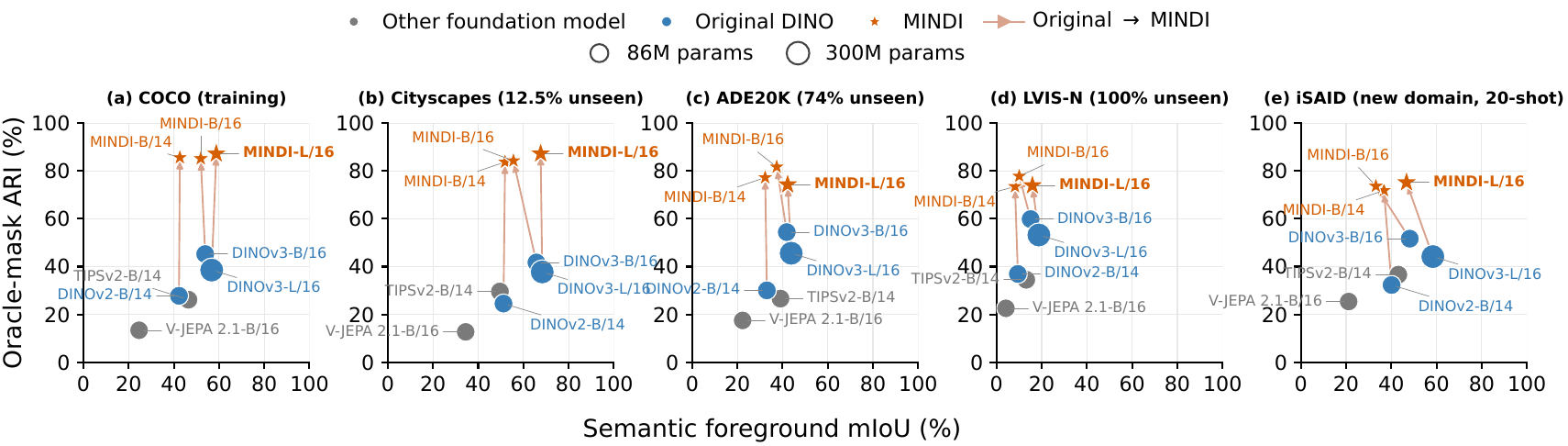}
  \caption{\textbf{Instance separability versus semantic preservation across
  frozen representations.} Arrows connect paired original DINO backbones to their MINDI
  counterparts; marker area encodes parameter count. MINDI moves representations
  predominantly upward, toward substantially greater instance ARI, without a
  commensurate decrease in semantic mIoU.}
  \label{fig:semantic-instance-tradeoff}
\end{figure*}

Table~\ref{tab:instance-generalization-compact} evaluates the instance space
with oracle semantics and counts, so it measures only whether the frozen
coordinates organize patches by object identity.  Every paired DINO/MINDI
backbone shows the same large shift, with MINDI-L/16 attaining the best score
on four of the six datasets.  On COCO, ARI increases from
$38.5$ to $87.2$; importantly, the gains do not disappear out of domain.
MINDI improves ARI by $60.8$ points on Pascal VOC, $49.5$ on Cityscapes,
$28.7$ on ADE20K, $20.7$ on LVIS-novel, and $31.0$ on iSAID.

\begin{table}[t]
  \centering
  \caption{\textbf{Instance structure with oracle semantic masks and oracle-$K$
  per-class $K$-means.} Values are ARI. All entries are measured; bold denotes
  the better score within each
  original-DINO/MINDI pair.}
  \label{tab:instance-generalization-compact}
  \setlength{\tabcolsep}{2.8pt}
  \resizebox{\columnwidth}{!}{%
  \begin{tabular}{@{}llcccccc@{}}
    \toprule
    Method & Arch. & COCO & VOC & City. & ADE & LVIS-N & iSAID \\
    \midrule
    TIPSv2~\cite{cao2026tipsv2} & ViT-B/14 &
    26.1 & 23.8 & 29.6 & 26.6 & 34.5 & 36.6 \\
    \addlinespace[1pt]
    V-JEPA~2.1~\cite{murlabadia2026vjepa21} & ViT-B/16 &
    13.4 & 10.4 & 12.7 & 17.5 & 22.5 & 25.4 \\
    \addlinespace[1pt]
    DINOv2~\cite{oquab2024dinov2} & ViT-B/14 &
    27.8 & 24.5 & 24.5 & 30.1 & 36.9 & 32.3 \\
    \mindirow \mindi{} & ViT-B/14 &
    \textbf{85.6} & \textbf{91.5} & \textbf{83.8} & \textbf{77.3} &
    \textbf{73.5} & \textbf{71.9} \\
    \addlinespace[1pt]
    DINOv3~\cite{simeoni2025dinov3} & ViT-S/16 &
    42.6 & 34.5 & 37.7 & 50.8 & 59.5 & 53.9 \\
    \mindirow \mindi{} & ViT-S/16 &
    \textbf{84.2} & \textbf{89.1} & \textbf{84.2} & \textbf{81.4} &
    \textbf{78.2} & \textbf{71.2} \\
    \addlinespace[1pt]
    DINOv3~\cite{simeoni2025dinov3} & ViT-B/16 &
    45.2 & 39.7 & 41.7 & 54.4 & 59.9 & 51.7 \\
    \mindirow \mindi{} & ViT-B/16 &
    \textbf{85.2} & \textbf{90.8} & \textbf{84.3} & \textbf{81.7} &
    \textbf{77.8} & \textbf{73.7} \\
    \addlinespace[1pt]
    DINOv3~\cite{simeoni2025dinov3} & ViT-L/16 &
    38.5 & 32.0 & 37.8 & 45.6 & 53.2 & 44.2 \\
    \mindirow \mindi{} & ViT-L/16 &
    \textbf{87.2} & \textbf{92.8} & \textbf{87.3} & \textbf{74.3} &
    \textbf{73.9} & \textbf{75.2} \\
    \bottomrule
  \end{tabular}}
\end{table}

\paragraph{Comparison with object-centric representation learning.}
Under the published Object-centric LeJEPA ADE20K protocol, which uses
image-wide foreground clustering with oracle instance counts, MINDI-B/16
obtains $71.9$ FG-ARI from its 384-dimensional instance subspace, compared
with the reported $42.3$ for Object-centric LeJEPA-B/16 and $35.4$ for
DINOv3-B/16~\cite{geusen2026objectcentric,simeoni2025dinov3}. This result is
reported separately because Table~\ref{tab:instance-generalization-compact}
uses per-category clustering.

\begin{figure*}[t]
  \centering
  \includegraphics[width=\textwidth]{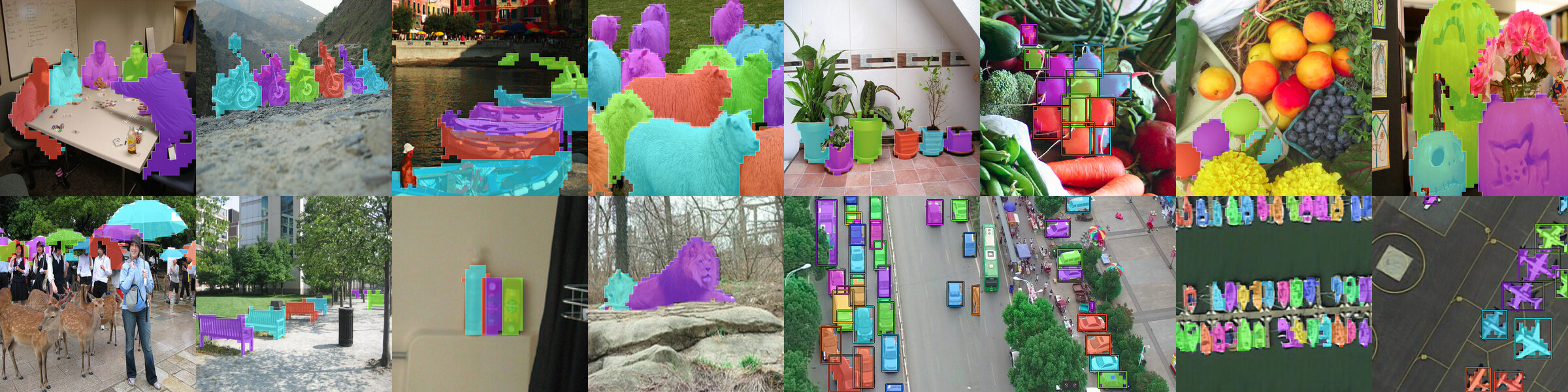}
  \caption{\textbf{Non-parametric instance segmentation with MINDI-B/16.}
  Representative final predictions on validation images from the evaluated
  datasets and additional aerial imagery. The four bottom-right examples come
  from unseen aerial domains~\cite{lyu2020uavid,zamir2019isaid}. Each color denotes one
  predicted instance; boxes are displayed for selected examples to make
  crowded groups easier to inspect. All displayed instance counts are
  estimated automatically. These masks are produced by the
  frozen-feature procedure of Sec.~\ref{sec:downstream_segmentation}, without
  a learned segmentation decoder or downstream gradient optimization.}
  \label{fig:nonparametric-instance-qualitative}
\end{figure*}

Figure~\ref{fig:semantic-instance-tradeoff} summarizes the central empirical
result across backbone scales and datasets.  Original foundation-model
features occupy a region with useful semantics but limited object separation.
MINDI moves the representation primarily along the instance axis.  This
behavior is not an artifact of model size: every arrow connects models with the
same architecture and inference cost. Nor is it restricted to categories seen
during training. These transfers suggest that the instance
space captures category-agnostic cues such as within-object coherence and
between-object discontinuity, rather than a closed-set instance classifier. Figure~\ref{fig:nonparametric-instance-qualitative} shows coherent
instance predictions from frozen MINDI-B/16 features with automatically
estimated counts across diverse scenes and domains.

\subsection{From representation to decoder-free grouping}
\label{sec:panoptic-probe}

Table~\ref{tab:cityscapes-panoptic-compact} evaluates the complete
frozen-feature pipeline on Cityscapes. With oracle counts, MINDI-L/16 improves
thing PQ over DINOv3-L/16 by $24.4$ points with oracle masks and $18.5$ points
with predicted masks. Stuff PQ is governed primarily by semantic-mask quality,
because stuff regions are not instance-clustered. The lower block additionally
replaces oracle counts with automatic estimation.

\begin{figure}[t]
  \centering
  \setlength{\unitlength}{\columnwidth}
  \begin{picture}(1,0.70875)
    \put(0.055,0){\includegraphics[width=0.945\columnwidth]{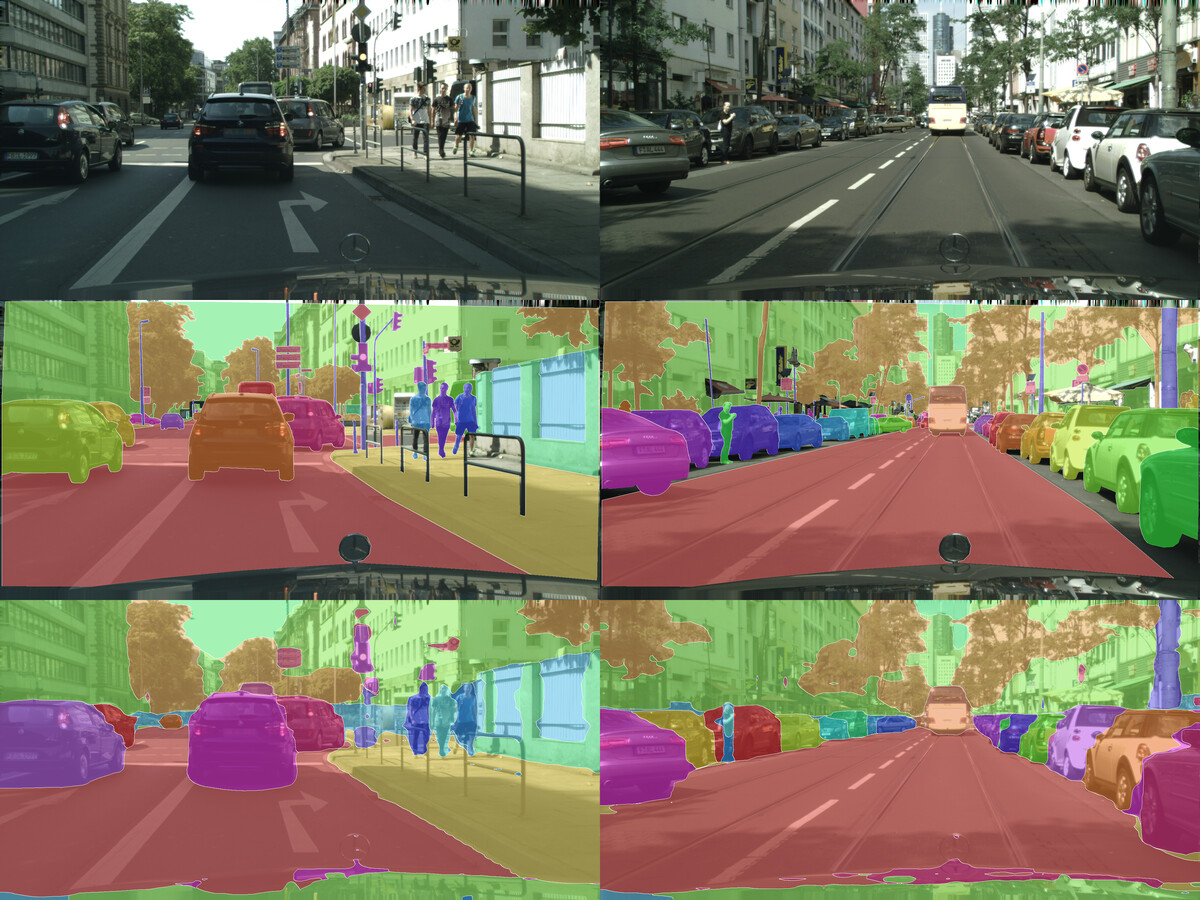}}
    \put(0.0275,0.590625){\makebox(0,0){\rotatebox[origin=c]{90}{\scriptsize\bfseries Input}}}
    \put(0.0275,0.354375){\makebox(0,0){\rotatebox[origin=c]{90}{\scriptsize\bfseries Ground Truth}}}
    \put(0.0275,0.118125){\makebox(0,0){\rotatebox[origin=c]{90}{\scriptsize\bfseries Prediction}}}
  \end{picture}
  \caption{\textbf{Fully predicted, decoder-free panoptic segmentation on
  Cityscapes with MINDI-L/16.} The first, second, and third rows show the input,
  ground truth, and prediction, respectively. Semantic masks, instance counts, and instance assignments are
  all inferred. Native-resolution renderings use bilinearly interpolated
  semantic and cluster-centroid distance maps before assignment;
  Table~\ref{tab:cityscapes-panoptic-compact} reports patch-grid scores.}
  \label{fig:cityscapes-panoptic-qualitative}
\end{figure}

\begin{table}[t]
  \centering
  \caption{\textbf{Cityscapes patch-panoptic analysis.} Upper: representations
  with oracle $K$; lower: automatic $K$ for MINDI-L/16. PC and GF are per-class
  and global-foreground L-method estimates, whose MAEs are computed per
  image/category group and per image, respectively. Dashes denote supplied
  $K$. Scores are patch-grid PQ, not official pixel-resolution PQ.}
  \label{tab:cityscapes-panoptic-compact}
  \setlength{\tabcolsep}{2.0pt}
  \resizebox{\columnwidth}{!}{%
  \begin{tabular}{@{}lllcccc@{}}
    \toprule
    Mask & Representation & Count & PQ & PQ$_\mathrm{Th}$ & PQ$_\mathrm{St}$ & MAE \\
    \midrule
    \multicolumn{7}{l}{\textit{Representation comparison with oracle $K$}} \\
    Oracle & DINOv3-L/16~\cite{simeoni2025dinov3} & Oracle $K$ & 84.4 & 63.0 & 100.0 & -- \\
    \mindirow Oracle & \mindi{}-L/16 & Oracle $K$ & \textbf{94.7} & \textbf{87.4} & 100.0 & -- \\
    Predicted & DINOv3-L/16~\cite{simeoni2025dinov3} & Oracle $K$ & 43.8 & 30.0 & \textbf{53.9} & -- \\
    \mindirow Predicted & \mindi{}-L/16 & Oracle $K$ & \textbf{50.9} & \textbf{48.5} & 52.7 & -- \\
    \midrule
    \multicolumn{7}{l}{\textit{Automatic count estimation with MINDI-L/16}} \\
    \mindirow Oracle & \mindi{}-L/16 & PC L-method & 72.3 & 34.2 & 100.0 & 2.51 \\
    \mindirow Oracle & \mindi{}-L/16 & GF L-method & \textbf{85.6} & \textbf{65.7} & 100.0 & 2.14 \\
    \mindirow Predicted & \mindi{}-L/16 & PC L-method & 38.4 & 18.9 & 52.7 & 3.11 \\
    \mindirow Predicted & \mindi{}-L/16 & GF L-method & \textbf{50.3} & \textbf{47.1} & 52.7 & 2.43 \\
    \bottomrule
  \end{tabular}}
\end{table}

Per-class count estimation substantially degrades thing PQ, from 48.5 with oracle counts to 18.9. In contrast, global-foreground estimation retains 47.1 thing PQ and reaches 50.3 overall PQ, close to the 50.9 obtained with oracle counts.\footnote{The supplementary material compares four instance-count estimation methods on Pascal VOC across oracle/predicted masks and per-class/global-foreground clustering.} 
Figure~\ref{fig:cityscapes-panoptic-qualitative} illustrates how
lightweight non-parametric grouping accesses the learned structure
for panoptic segmentation.

\subsection{Ablation studies}
\label{sec:exp-ablations}

We ablate the design choices responsible for MINDI's semantic--instance
trade-off and evaluate the sensitivity of its training and downstream
clustering procedures.

\paragraph{Robustness to same-category multiplicity.}
We stratify oracle-mask, oracle-$K$ ARI by the number of same-category
instances in the original-resolution annotations. Each bin uses the common
set of image/category groups available to all representations, preventing
cohort differences from confounding the comparison.

\begin{figure}[t]
  \centering
  \includegraphics[width=\columnwidth]{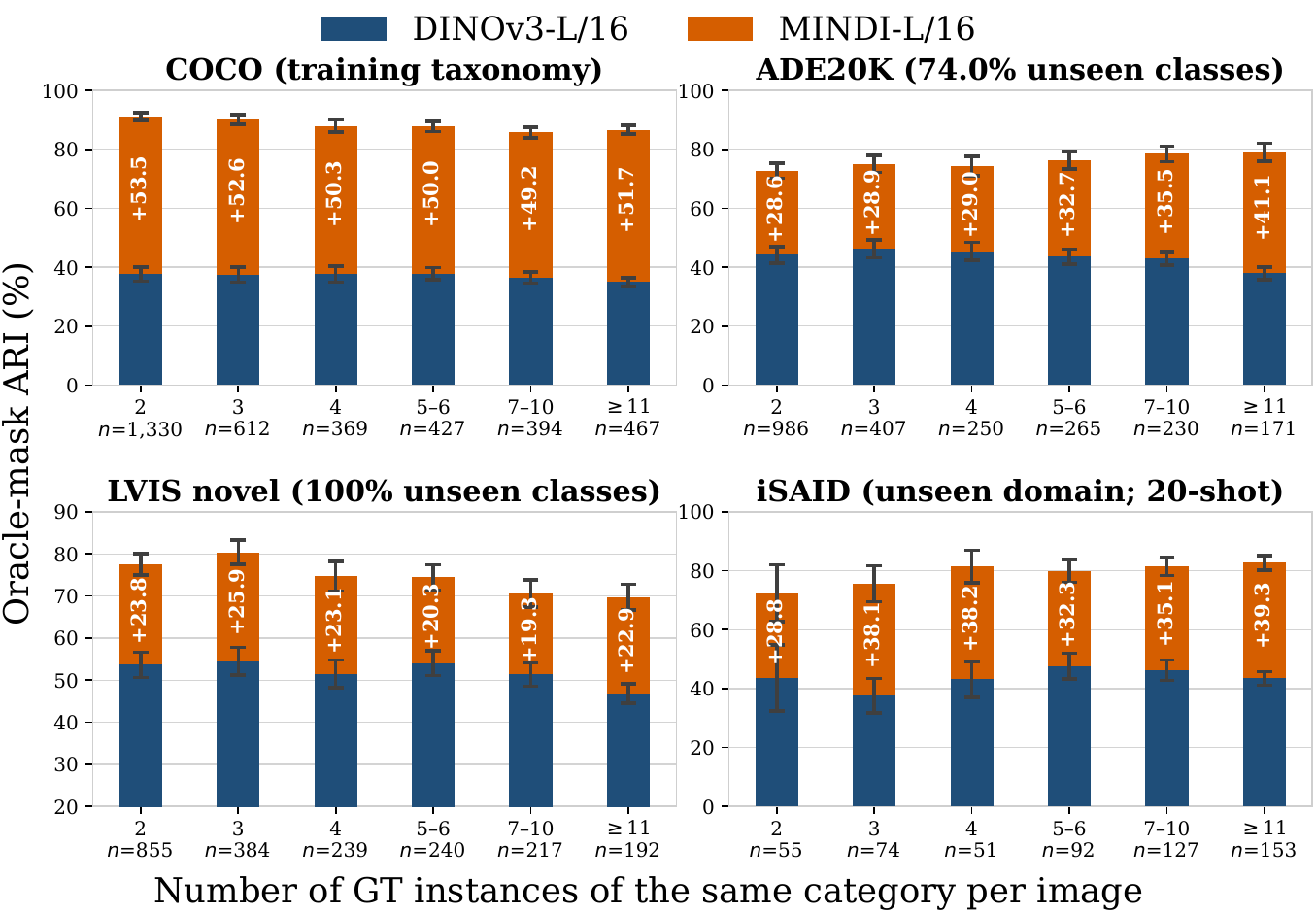}
  \caption{\textbf{Instance separation under increasing same-category
  multiplicity.} Bars report oracle-mask ARI for DINOv3-L/16 and MINDI-L/16,
  grouped by the number of GT instances of one category in an image.  MINDI is
  drawn behind its paired baseline; white labels give the absolute ARI gain.
  The value below each bin is its number of image/category groups.  Error bars
  are approximate 95\% confidence intervals of the mean, computed as
  $1.96$ standard errors on either side.}
  \label{fig:instance-multiplicity-ablation}
\end{figure}

MINDI retains large gains across all multiplicity bins in Fig.~\ref{fig:instance-multiplicity-ablation}: $49.2$-$53.5$ ARI
points on COCO, $28.6$-$41.1$ on ADE20K, $19.3$-$25.9$ on LVIS novel, and
$28.8$-$39.3$ on cross-domain iSAID. Its instance structure remains
effective as category identity becomes increasingly ambiguous.

\paragraph{Semantic distillation and projector design.}
All headline MINDI-B/16 results use the nominal configuration:
a linear semantic projector, learning rate $10^{-4}$,
purity $0.8$, and temperature $0.1$. Table~\ref{tab:training-recipe-ablation}
isolates the semantic loss and projector architecture on Pascal VOC.

\begin{table}[t]
  \centering
  \caption{\textbf{Semantic distillation and projector ablation for MINDI-B/16 on
  Pascal VOC.} Semantic mIoU uses Mahalanobis prototypes on the semantic half;
  ARI uses oracle masks and oracle-$K$ per-class $K$-means on the
  instance half. Projectors are discarded at inference.}
  \label{tab:training-recipe-ablation}
  \setlength{\tabcolsep}{2.5pt}
  \resizebox{\columnwidth}{!}{%
  \begin{tabular}{@{}llccrr@{}}
    \toprule
    Variant & Projector & MSE & Cos. & Sem. mIoU & ARI \\
    \midrule
    \mindirow Nominal & Linear & \cmark & \cmark & 69.5 & 90.8 \\
    MSE only & Linear & \cmark & -- & 70.7 & 91.0 \\
    Cosine only & Linear & -- & \cmark & 71.7 & 89.7 \\
    MLP+LN & MLP+LN & \cmark & \cmark &
      \textbf{73.3} & \textbf{91.4} \\
    \bottomrule
  \end{tabular}}
\end{table}

The single-term variants remain close to the nominal model: MSE-only slightly
improves both metrics, whereas cosine-only improves semantic mIoU at a small
ARI cost. Replacing the linear projector with MLP+LN provides the strongest
result, improving semantic mIoU by $3.8$ points and ARI by $0.6$. Nevertheless,
all headline results use the same nominal linear-projector checkpoint;
projectors are discarded at inference and gains from individual variants are
not assumed to compose.\footnote{Complete training-recipe and touching-instance
ablations are reported in the supplement.}

\paragraph{Are the two halves genuinely specialized?}
Table~\ref{tab:representation-view-ablation} compares explicit coordinate
separation with instance-only, shared-coordinate, and two-backbone controls.
SupCon applies the instance-supervised contrastive objective to the full
feature vector, whereas Shared KD+SupCon applies semantic distillation and the
same contrastive objective to the same full set of coordinates.
MINDI retains comparable instance ARI to shared-coordinate training
($90.8$ versus $90.1$) while improving semantic mIoU from $52.3$ to $69.5$.
Cross-view evaluation confirms specialization: the semantic half is stronger
for semantic segmentation, whereas the instance half is substantially
stronger for clustering. The two-backbone control reaches similar task-wise
scores but requires two encoders and forward passes.

\begin{table}[t]
  \centering
  \caption{\textbf{Representation-design ablation on Pascal VOC with DINOv3-B/16.}
  Each row specifies the view used by the semantic and instance probes;
  ``left'' and ``right'' are equal coordinate halves. Semantic mIoU uses
  Mahalanobis prototypes, while ARI uses oracle masks and oracle-$K$ per-class
  $K$-means. T-ARI restricts evaluation to same-class touching instances.
  $^\dagger$The two-backbone control combines independently measured original
  and SupCon encoders and requires two forward passes. All entries are
  measured.}
  \label{tab:representation-view-ablation}
  \setlength{\tabcolsep}{2.5pt}
  \resizebox{\columnwidth}{!}{%
  \begin{tabular}{@{}lllccc@{}}
    \toprule
    Backbone & Sem. view & Inst. view & Sem. mIoU & ARI & T-ARI \\
    \midrule
    Original DINOv3 & Full & Full & 74.7 & 39.7 & 30.7 \\
    SupCon & Full & Full & 29.0 & 90.7 & 84.4 \\
    Shared KD+SupCon & Full & Full & 52.3 & 90.1 & 84.7 \\
    \midrule
    \mindirow \mindi{} semantic half & Left & Left & 69.5 & 47.4 & 34.5 \\
    \mindirow \mindi{} instance half & Right & Right & 41.9 & 90.8 & 85.5 \\
    \mindirow \mindi{} & Left & Right & 69.5 & 90.8 & 85.5 \\
    \midrule
    Two-backbone control$^\dagger$ & Orig. full & SupCon full & 74.7 & 90.7 & 84.4 \\
    \bottomrule
  \end{tabular}}
\end{table}

\subsection{Qualitative representation analysis}
\label{sec:qualitative}

\begin{figure}[t]
  \centering
  \includegraphics[width=0.95\columnwidth]{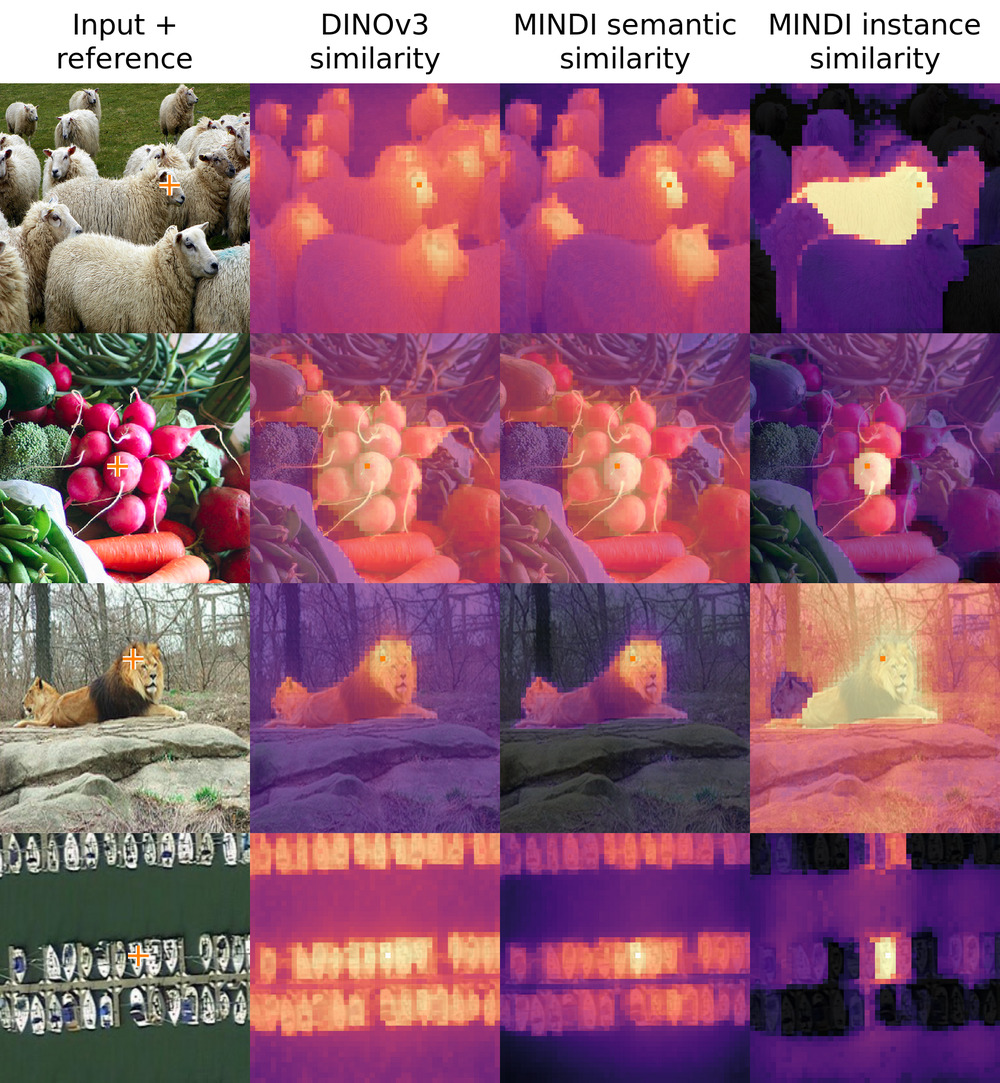}
  \caption{\textbf{Complementary similarity geometry in MINDI-B/16.}
  Rows show sheep, radish, lion, and aerial boats. For the reference patch
  marked in orange, columns compare cosine similarity in original DINOv3-B/16
  and the MINDI semantic and instance coordinates. Radish and lion are absent
  from the COCO supervision taxonomy; the final row evaluates an unseen aerial
  domain.}
  \label{fig:qualitative-representation-comparison}
\end{figure}

Figure~\ref{fig:qualitative-representation-comparison} shows that MINDI exposes
complementary geometries beyond the training taxonomy and domain: semantic
coordinates preserve category affinity, whereas instance coordinates
localize similarity to the selected object.

\section{Conclusion}
\label{sec:conclusion}

We introduced \textsc{MINDI}, a representation-learning framework that
organizes foundation-model patch features into complementary semantic and
instance subspaces, accessible in one forward pass without increasing
output width. Across six datasets and multiple backbones, MINDI
substantially improves instance separation, including across unseen
categories and domains. Controlled ablations show that explicit coordinate
separation preserves more semantic utility than shared-coordinate training.
Semantic prototypes and non-parametric clustering use the learned structure
to produce decoder-free segmentation, while semantic transfer remains
sensitive to domain shift. These findings support complementary subspaces
as a practical design for learning transferable instance structure alongside
pretrained semantic knowledge.

\clearpage

{
    \small
    \bibliographystyle{ieeenat_fullname}
    \bibliography{main}

@String(CVPR = {CVPR})

@String(ICCV = {ICCV})

@String(ECCV = {ECCV})

@String(NIPS = {NeurIPS})

@String(BMVC = {BMVC})

@String(ICLR = {ICLR})

@inproceedings{caron2021dino,
  author = {Mathilde Caron and Hugo Touvron and Ishan Misra and
            Herv{\'e} J{\'e}gou and Julien Mairal and Piotr Bojanowski and
            Armand Joulin},
  title = {Emerging Properties in Self-Supervised Vision Transformers},
  booktitle = ICCV,
  year = {2021},
  url = {https://arxiv.org/abs/2104.14294}
}

@article{oquab2024dinov2,
  author = {Maxime Oquab and Timoth{\'e}e Darcet and Th{\'e}o Moutakanni and
            Huy V. Vo and Marc Szafraniec and Vasil Khalidov and
            Pierre Fernandez and Daniel Haziza and Francisco Massa and
            Alaaeldin El-Nouby and Mahmoud Assran and Nicolas Ballas and
            Wojciech Galuba and Russell Howes and Po-Yao Huang and
            Shang-Wen Li and Ishan Misra and Michael Rabbat and Vasu Sharma and
            Gabriel Synnaeve and Hu Xu and Herv{\'e} J{\'e}gou and
            Julien Mairal and Patrick Labatut and Armand Joulin and
            Piotr Bojanowski},
  title = {{DINOv2}: Learning Robust Visual Features without Supervision},
  journal = {Transactions on Machine Learning Research},
  year = {2024},
  url = {https://arxiv.org/abs/2304.07193}
}

@article{simeoni2025dinov3,
  author = {Oriane Sim{\'e}oni and Huy V. Vo and Maximilian Seitzer and
            Federico Baldassarre and Maxime Oquab and Cijo Jose and
            Vasil Khalidov and Marc Szafraniec and Seungeun Yi and
            Micha{\"e}l Ramamonjisoa and Francisco Massa and Daniel Haziza and
            Luca Wehrstedt and Jianyuan Wang and Timoth{\'e}e Darcet and
            Th{\'e}o Moutakanni and Leonel Sentana and Claire Roberts and
            Andrea Vedaldi and Jamie Tolan and John Brandt and Camille Couprie and
            Julien Mairal and Herv{\'e} J{\'e}gou and Patrick Labatut and
            Piotr Bojanowski},
  title = {{DINOv3}},
  journal = {arXiv preprint arXiv:2508.10104},
  year = {2025},
  url = {https://arxiv.org/abs/2508.10104}
}

@article{geusen2026objectcentric,
  author = {Jakob Geusen and Ender Konukoglu},
  title = {Mask-Supervised Object-Centric Representation Learning with
           {LeJEPA}},
  journal = {arXiv preprint arXiv:2607.02404},
  year = {2026},
  url = {https://arxiv.org/abs/2607.02404}
}

@article{debrabandere2017discriminative,
  author = {Bert De Brabandere and Davy Neven and Luc Van Gool},
  title = {Semantic Instance Segmentation with a Discriminative Loss
           Function},
  journal = {arXiv preprint arXiv:1708.02551},
  year = {2017},
  url = {https://arxiv.org/abs/1708.02551}
}

@inproceedings{kong2018recurrent,
  author = {Shu Kong and Charless C. Fowlkes},
  title = {Recurrent Pixel Embedding for Instance Grouping},
  booktitle = CVPR,
  pages = {9018--9028},
  year = {2018},
  url = {https://vision.ics.uci.edu/papers/recurrent-pixel-embedding-for-instance-grouping-2018/}
}

@inproceedings{neven2019spatial,
  author = {Davy Neven and Bert De Brabandere and Marc Proesmans and
            Luc Van Gool},
  title = {Instance Segmentation by Jointly Optimizing Spatial Embeddings and
           Clustering Bandwidth},
  booktitle = CVPR,
  pages = {8837--8845},
  year = {2019},
  url = {https://arxiv.org/abs/1906.11109}
}

@inproceedings{kerola2021hierarchical,
  author = {Tommi Kerola and Jie Li and Atsushi Kanehira and Yasunori Kudo and
            Alexis Vallet and Adrien Gaidon},
  title = {Hierarchical Lov{\'a}sz Embeddings for Proposal-Free Panoptic
           Segmentation},
  booktitle = CVPR,
  pages = {14413--14423},
  year = {2021},
  url = {https://openaccess.thecvf.com/content/CVPR2021/papers/Kerola_Hierarchical_Lovasz_Embeddings_for_Proposal-Free_Panoptic_Segmentation_CVPR_2021_paper.pdf}
}

@inproceedings{locatello2020slot,
  author = {Francesco Locatello and Dirk Weissenborn and Thomas Unterthiner and
            Aravindh Mahendran and Georg Heigold and Jakob Uszkoreit and
            Alexey Dosovitskiy and Thomas Kipf},
  title = {Object-Centric Learning with Slot Attention},
  booktitle = NIPS,
  volume = {33},
  pages = {11525--11538},
  year = {2020},
  url = {https://arxiv.org/abs/2006.15055}
}

@inproceedings{seitzer2023dinosaur,
  author = {Maximilian Seitzer and Max Horn and Andrii Zadaianchuk and
            Dominik Zietlow and Tianjun Xiao and Carl-Johann Simon-Gabriel and
            Tong He and Zheng Zhang and Bernhard Sch{\"o}lkopf and Thomas Brox and
            Francesco Locatello},
  title = {Bridging the Gap to Real-World Object-Centric Learning},
  booktitle = ICLR,
  year = {2023},
  url = {https://openreview.net/forum?id=b9tUk-f_aG}
}

@inproceedings{didolkar2025ctrlo,
  author = {Aniket Didolkar and Andrii Zadaianchuk and Rabiul Awal and
            Maximilian Seitzer and Efstratios Gavves and Aishwarya Agrawal},
  title = {{CTRL-O}: Language-Controllable Object-Centric Visual
           Representation Learning},
  booktitle = CVPR,
  year = {2025},
  url = {https://openaccess.thecvf.com/content/CVPR2025/papers/Didolkar_CTRL-O_Language-Controllable_Object-Centric_Visual_Representation_Learning_CVPR_2025_paper.pdf}
}

@inproceedings{nguyen2026coda,
  author = {Bac Nguyen and Yuhta Takida and Naoki Murata and Chieh-Hsin Lai and
            Toshimitsu Uesaka and Stefano Ermon and Yuki Mitsufuji},
  title = {Improved Object-Centric Diffusion Learning with Registers and
           Contrastive Alignment},
  booktitle = ICLR,
  year = {2026},
  url = {https://arxiv.org/abs/2601.01224}
}

@inproceedings{henaff2021detcon,
  author = {Olivier J. H{\'e}naff and Skanda Koppula and
            Jean-Baptiste Alayrac and A{\"a}ron van den Oord and Oriol Vinyals and
            Jo{\~a}o Carreira},
  title = {Efficient Visual Pretraining with Contrastive Detection},
  booktitle = ICCV,
  year = {2021},
  url = {https://openaccess.thecvf.com/content/ICCV2021/papers/Henaff_Efficient_Visual_Pretraining_With_Contrastive_Detection_ICCV_2021_paper.pdf}
}

@inproceedings{wen2022slotcon,
  author = {Xin Wen and Bingchen Zhao and Anlin Zheng and Xiangyu Zhang and
            Xiaojuan Qi},
  title = {Self-Supervised Visual Representation Learning with Semantic
           Grouping},
  booktitle = NIPS,
  year = {2022},
  url = {https://proceedings.neurips.cc/paper_files/paper/2022/hash/6818dcc65fdf3cbd4b05770fb957803e-Abstract-Conference.html}
}

@inproceedings{lebailly2024cribo,
  author = {Tim Lebailly and Thomas Stegm{\"u}ller and Behzad Bozorgtabar and
            Jean-Philippe Thiran and Tinne Tuytelaars},
  title = {Cr{IB}o: Self-Supervised Learning via Cross-Image Object-Level
           Bootstrapping},
  booktitle = ICLR,
  year = {2024},
  url = {https://openreview.net/forum?id=3M0GXoUEzP}
}

@inproceedings{djukic2025ocebo,
  author = {Nikola {\DJ}uki{\'c} and Tim Lebailly and Tinne Tuytelaars},
  title = {Object-Centric Pretraining via Target Encoder Bootstrapping},
  booktitle = ICLR,
  year = {2025},
  url = {https://proceedings.iclr.cc/paper_files/paper/2025/file/c8e9a2beb84ab1a616edb89581c4b32a-Paper-Conference.pdf}
}

@inproceedings{didolkar2025ftdinosaur,
  author = {Aniket Didolkar and Andrii Zadaianchuk and Anirudh Goyal and
            Mike C. Mozer and Yoshua Bengio and Georg Martius and
            Maximilian Seitzer},
  title = {On the Transfer of Object-Centric Representation Learning},
  booktitle = ICLR,
  year = {2025},
  url = {https://proceedings.iclr.cc/paper_files/paper/2025/file/e9b0ae84d6879b30c78cb8537466a4e0-Paper-Conference.pdf}
}

@inproceedings{nguyen2024rmae,
  author = {Duy-Kien Nguyen and Vaibhav Aggarwal and Yanghao Li and
            Martin R. Oswald and Alexander Kirillov and Cees G. M. Snoek and
            Xinlei Chen},
  title = {{R-MAE}: Regions Meet Masked Autoencoders},
  booktitle = ICLR,
  year = {2024},
  url = {https://proceedings.iclr.cc/paper_files/paper/2024/file/cffbaf4f47546ece96bb42c0edda40ee-Paper-Conference.pdf}
}

@inproceedings{wen2025slotmim,
  author = {Xin Wen and Bingchen Zhao and Yilun Chen and Jiangmiao Pang and
            Xiaojuan Qi},
  title = {A Data-Centric Revisit of Pre-Trained Vision Models for Robot
           Learning},
  booktitle = CVPR,
  year = {2025},
  url = {https://openaccess.thecvf.com/content/CVPR2025/papers/Wen_A_Data-Centric_Revisit_of_Pre-Trained_Vision_Models_for_Robot_Learning_CVPR_2025_paper.pdf}
}

@article{li2026motion,
  author = {Boshi Li and Xiaohui Wang and Xiaoyang Wu and Zhichao Li and
            Ya Yang and Naiyan Wang},
  title = {Object Concepts Emerge from Motion},
  journal = {arXiv preprint arXiv:2609.04348},
  year = {2026},
  url = {https://arxiv.org/abs/2609.04348}
}

@inproceedings{rawlekar2026objectdino,
  author = {Samyak Rawlekar and Amitabh Swain and Yujun Cai and Yiwei Wang and
            Ming-Hsuan Yang and Narendra Ahuja},
  title = {Finding Distributed Object-Centric Properties in Self-Supervised
           Transformers},
  booktitle = CVPR,
  year = {2026},
  url = {https://openaccess.thecvf.com/content/CVPR2026/papers/Rawlekar_Finding_Distributed_Object-Centric_Properties_in_Self-Supervised_Transformers_CVPR_2026_paper.pdf}
}

@inproceedings{khangaonkar2025gen2seg,
  author = {Om Khangaonkar and Hamed Pirsiavash},
  title = {{gen2seg}: Generative Models Enable Generalizable Instance
           Segmentation},
  booktitle = ICLR,
  year = {2026},
  url = {https://proceedings.iclr.cc/paper_files/paper/2026/hash/b54d1757c190ba20dbc4f9e4a2f54149-Abstract-Conference.html}
}

@article{ranzinger2024phis,
  author = {Mike Ranzinger and Jon Barker and Greg Heinrich and
            Pavlo Molchanov and Jan Kautz and Bryan Catanzaro and Andrew Tao},
  title = {{PHI-S}: Distribution Balancing for Label-Free Multi-Teacher
           Distillation},
  journal = {arXiv preprint arXiv:2410.01680},
  year = {2024},
  url = {https://arxiv.org/abs/2410.01680}
}

@inproceedings{sariyildiz2024unic,
  author = {Mert Bulent Sariyildiz and Philippe Weinzaepfel and
            Thomas Lucas and Diane Larlus and Yannis Kalantidis},
  title = {{UNIC}: Universal Classification Models via Multi-Teacher
           Distillation},
  booktitle = ECCV,
  pages = {353--371},
  year = {2024},
  url = {https://www.ecva.net/papers/eccv_2024/papers_ECCV/papers/00581.pdf}
}

@inproceedings{cao2026tipsv2,
  author = {Bingyi Cao and Koert Chen and Kevis-Kokitsi Maninis and
            Kaifeng Chen and Arjun Karpur and Ye Xia and Sahil Dua and
            Tanmaya Dabral and Guangxing Han and Bohyung Han and
            Joshua Ainslie and Alex Bewley and Mithun Jacob and
            Ren{\'e} Wagner and Washington Ramos and Krzysztof Choromanski and
            Mojtaba Seyedhosseini and Howard Zhou and Andr{\'e} Araujo},
  title = {{TIPSv2}: Advancing Vision-Language Pretraining with Enhanced
           Patch-Text Alignment},
  booktitle = CVPR,
  pages = {29325--29335},
  year = {2026},
  url = {https://openaccess.thecvf.com/content/CVPR2026/html/Cao_TIPSv2_Advancing_Vision-Language_Pretraining_with_Enhanced_Patch-Text_Alignment_CVPR_2026_paper.html}
}

@article{murlabadia2026vjepa21,
  author = {Lorenzo Mur-Labadia and Matthew Muckley and Amir Bar and
            Mido Assran and Koustuv Sinha and Mike Rabbat and Yann LeCun and
            Nicolas Ballas and Adrien Bardes},
  title = {{V-JEPA} 2.1: Unlocking Dense Features in Video Self-Supervised
           Learning},
  journal = {arXiv preprint arXiv:2603.14482},
  year = {2026},
  url = {https://arxiv.org/abs/2603.14482}
}

@inproceedings{lin2014coco,
  author = {Tsung-Yi Lin and Michael Maire and Serge Belongie and James Hays
            and Pietro Perona and Deva Ramanan and Piotr Doll{\'a}r and
            C. Lawrence Zitnick},
  title = {Microsoft {COCO}: Common Objects in Context},
  booktitle = ECCV,
  year = {2014},
  doi = {10.1007/978-3-319-10602-1_48}
}

@article{everingham2015pascal,
  author = {Mark Everingham and S. M. Ali Eslami and Luc Van Gool and
            Christopher K. I. Williams and John Winn and Andrew Zisserman},
  title = {The {Pascal} Visual Object Classes Challenge: A Retrospective},
  journal = {International Journal of Computer Vision},
  volume = {111},
  number = {1},
  pages = {98--136},
  year = {2015},
  doi = {10.1007/s11263-014-0733-5}
}

@inproceedings{cordts2016cityscapes,
  author = {Marius Cordts and Mohamed Omran and Sebastian Ramos and
            Timo Rehfeld and Markus Enzweiler and Rodrigo Benenson and
            Uwe Franke and Stefan Roth and Bernt Schiele},
  title = {The {Cityscapes} Dataset for Semantic Urban Scene Understanding},
  booktitle = CVPR,
  year = {2016},
  url = {https://openaccess.thecvf.com/content_cvpr_2016/html/Cordts_The_Cityscapes_Dataset_CVPR_2016_paper.html}
}

@inproceedings{zhou2017ade20k,
  author = {Bolei Zhou and Hang Zhao and Xavier Puig and Sanja Fidler and
            Adela Barriuso and Antonio Torralba},
  title = {Scene Parsing through {ADE20K} Dataset},
  booktitle = CVPR,
  year = {2017},
  url = {https://openaccess.thecvf.com/content_cvpr_2017/html/Zhou_Scene_Parsing_Through_CVPR_2017_paper.html}
}

@inproceedings{gupta2019lvis,
  author = {Agrim Gupta and Piotr Doll{\'a}r and Ross Girshick},
  title = {{LVIS}: A Dataset for Large Vocabulary Instance Segmentation},
  booktitle = CVPR,
  year = {2019},
  url = {https://openaccess.thecvf.com/content_CVPR_2019/html/Gupta_LVIS_A_Dataset_for_Large_Vocabulary_Instance_Segmentation_CVPR_2019_paper.html}
}

@inproceedings{zamir2019isaid,
  author = {Syed Waqas Zamir and Aditya Arora and Akshita Gupta and
            Salman Khan and Guolei Sun and Fahad Shahbaz Khan and Fan Zhu and
            Ling Shao and Gui-Song Xia and Xiang Bai},
  title = {{iSAID}: A Large-scale Dataset for Instance Segmentation in Aerial Images},
  booktitle = {Proceedings of the IEEE/CVF Conference on Computer Vision and Pattern Recognition Workshops},
  year = {2019},
  url = {https://openaccess.thecvf.com/content_CVPRW_2019/html/DOAI/Zamir_iSAID_A_Large-scale_Dataset_for_Instance_Segmentation_in_Aerial_Images_CVPRW_2019_paper.html}
}

@article{lyu2020uavid,
  author = {Ye Lyu and George Vosselman and Gui-Song Xia and Alper Yilmaz and
            Michael Ying Yang},
  title = {{UAVid}: A Semantic Segmentation Dataset for {UAV} Imagery},
  journal = {ISPRS Journal of Photogrammetry and Remote Sensing},
  volume = {165},
  pages = {108--119},
  year = {2020},
  doi = {10.1016/j.isprsjprs.2020.05.009},
  url = {https://doi.org/10.1016/j.isprsjprs.2020.05.009}
}

@inproceedings{khosla2020supervised,
  author = {Prannay Khosla and Piotr Teterwak and Chen Wang and Aaron Sarna and
            Yonglong Tian and Phillip Isola and Aaron Maschinot and Ce Liu and
            Dilip Krishnan},
  title = {Supervised Contrastive Learning},
  booktitle = {Advances in Neural Information Processing Systems},
  volume = {33},
  pages = {18661--18673},
  year = {2020},
  url = {https://proceedings.neurips.cc/paper/2020/hash/d89a66c7c80a29b1bdbab0f2a1a94af8-Abstract.html}
}

@inproceedings{salvador2004determining,
  author = {Stan Salvador and Philip Chan},
  title = {Determining the Number of Clusters/Segments in Hierarchical
           Clustering/Segmentation Algorithms},
  booktitle = {Proceedings of the 16th IEEE International Conference on Tools
               with Artificial Intelligence},
  pages = {576--584},
  year = {2004},
  doi = {10.1109/ICTAI.2004.50}
}

@inproceedings{satopaa2011finding,
  author = {Ville Satopaa and Jeannie Albrecht and David Irwin and
            Barath Raghavan},
  title = {Finding a ``Kneedle'' in a Haystack: Detecting Knee Points in
           System Behavior},
  booktitle = {31st International Conference on Distributed Computing Systems
               Workshops},
  pages = {166--171},
  year = {2011},
  doi = {10.1109/ICDCSW.2011.20}
}

@article{calinski1974dendrite,
  author = {Tadeusz Cali{\'n}ski and Jerzy Harabasz},
  title = {A Dendrite Method for Cluster Analysis},
  journal = {Communications in Statistics},
  volume = {3},
  number = {1},
  pages = {1--27},
  year = {1974},
  doi = {10.1080/03610927408827101}
}

@article{davies1979cluster,
  author = {David L. Davies and Donald W. Bouldin},
  title = {A Cluster Separation Measure},
  journal = {IEEE Transactions on Pattern Analysis and Machine Intelligence},
  volume = {PAMI-1},
  number = {2},
  pages = {224--227},
  year = {1979},
  doi = {10.1109/TPAMI.1979.4766909}
}

@inproceedings{pariza2025neco,
  author = {Valentinos Pariza and Mohammadreza Salehi and Gertjan J. Burghouts
            and Francesco Locatello and Yuki M. Asano},
  title = {Near, Far: Patch-Ordering Enhances Vision Foundation Models'
           Scene Understanding},
  booktitle = ICLR,
  year = {2025},
  url = {https://proceedings.iclr.cc/paper_files/paper/2025/hash/fbc9981dd6316378aee7fd5975250f21-Abstract-Conference.html}
}

@inproceedings{sirko2025dip,
  author = {Sophia Sirko-Galouchenko and Spyros Gidaris and
            Anton{\'\i}n Vobeck{\'y} and Andrei Bursuc and Nicolas Thome},
  title = {{DIP}: Unsupervised Dense In-Context Post-Training of Visual
           Representations},
  booktitle = ICCV,
  pages = {4264--4274},
  year = {2025},
  url = {https://openaccess.thecvf.com/content/ICCV2025/html/Sirko-Galouchenko_DIP_Unsupervised_Dense_In-Context_Post-training_of_Visual_Representations_ICCV_2025_paper.html}
}

@inproceedings{ranzinger2024radio,
  author = {Mike Ranzinger and Greg Heinrich and Jan Kautz and Pavlo Molchanov},
  title = {{AM-RADIO}: Agglomerative Vision Foundation Model: Reduce All
           Domains Into One},
  booktitle = CVPR,
  pages = {12490--12500},
  year = {2024},
  url = {https://arxiv.org/abs/2312.06709}
}

@inproceedings{heinrich2025radio25,
  author = {Greg Heinrich and Mike Ranzinger and Hongxu Yin and Yao Lu and
            Jan Kautz and Andrew Tao and Bryan Catanzaro and Pavlo Molchanov},
  title = {{RADIOv2.5}: Improved Baselines for Agglomerative Vision
           Foundation Models},
  booktitle = CVPR,
  pages = {22487--22497},
  year = {2025},
  url = {https://openaccess.thecvf.com/content/CVPR2025/html/Heinrich_RADIOv2.5_Improved_Baselines_for_Agglomerative_Vision_Foundation_Models_CVPR_2025_paper.html}
}

@inproceedings{cheng2022mask2former,
  author = {Bowen Cheng and Ishan Misra and Alexander G. Schwing and
            Alexander Kirillov and Rohit Girdhar},
  title = {Masked-Attention Mask Transformer for Universal Image Segmentation},
  booktitle = CVPR,
  pages = {1290--1299},
  year = {2022},
  url = {https://openaccess.thecvf.com/content/CVPR2022/html/Cheng_Masked-Attention_Mask_Transformer_for_Universal_Image_Segmentation_CVPR_2022_paper.html}
}

@inproceedings{kerssies2025eomt,
  author = {Tommie Kerssies and Niccol{\`o} Cavagnero and Alexander Hermans and
            Narges Norouzi and Giuseppe Averta and Bastian Leibe and
            Gijs Dubbelman and Daan de Geus},
  title = {Your {ViT} Is Secretly an Image Segmentation Model},
  booktitle = CVPR,
  pages = {25303--25313},
  year = {2025},
  url = {https://openaccess.thecvf.com/content/CVPR2025/html/Kerssies_Your_ViT_is_Secretly_an_Image_Segmentation_Model_CVPR_2025_paper.html}
}

@inproceedings{simeoni2021lost,
  author = {Oriane Sim{\'e}oni and Gilles Puy and Huy V. Vo and Simon Roburin
            and Spyros Gidaris and Andrei Bursuc and Patrick P{\'e}rez and
            Renaud Marlet and Jean Ponce},
  title = {Localizing Objects with Self-Supervised Transformers and No Labels},
  booktitle = BMVC,
  year = {2021},
  url = {https://arxiv.org/abs/2109.14279}
}

@inproceedings{wang2022tokencut,
  author = {Yangtao Wang and Xi Shen and Shell Xu Hu and Yuan Yuan and
            James L. Crowley and Dominique Vaufreydaz},
  title = {Self-Supervised Transformers for Unsupervised Object Discovery
           Using Normalized Cut},
  booktitle = CVPR,
  pages = {14543--14553},
  year = {2022},
  url = {https://openaccess.thecvf.com/content/CVPR2022/html/Wang_Self-Supervised_Transformers_for_Unsupervised_Object_Discovery_Using_Normalized_Cut_CVPR_2022_paper.html}
}

@inproceedings{melaskyriazi2022spectral,
  author = {Luke Melas-Kyriazi and Christian Rupprecht and Iro Laina and
            Andrea Vedaldi},
  title = {Deep Spectral Methods: A Surprisingly Strong Baseline for
           Unsupervised Semantic Segmentation and Localization},
  booktitle = CVPR,
  pages = {8364--8375},
  year = {2022},
  url = {https://openaccess.thecvf.com/content/CVPR2022/html/Melas-Kyriazi_Deep_Spectral_Methods_A_Surprisingly_Strong_Baseline_for_Unsupervised_Semantic_CVPR_2022_paper.html}
}

@inproceedings{simeoni2023found,
  author = {Oriane Sim{\'e}oni and Chlo{\'e} Sekkat and Gilles Puy and
            Anton{\'\i}n Vobeck{\'y} and {\'E}loi Zablocki and Patrick P{\'e}rez},
  title = {Unsupervised Object Localization: Observing the Background to
           Discover Objects},
  booktitle = CVPR,
  pages = {3176--3186},
  year = {2023},
  url = {https://openaccess.thecvf.com/content/CVPR2023/html/Simeoni_Unsupervised_Object_Localization_Observing_the_Background_To_Discover_Objects_CVPR_2023_paper.html}
}

@inproceedings{wang2023cutler,
  author = {Xudong Wang and Rohit Girdhar and Stella X. Yu and Ishan Misra},
  title = {Cut and Learn for Unsupervised Object Detection and Instance
           Segmentation},
  booktitle = CVPR,
  pages = {3124--3134},
  year = {2023},
  url = {https://openaccess.thecvf.com/content/CVPR2023/html/Wang_Cut_and_Learn_for_Unsupervised_Object_Detection_and_Instance_Segmentation_CVPR_2023_paper.html}
}

@inproceedings{niu2024u2seg,
  author = {Dantong Niu and Xudong Wang and Xinyang Han and Long Lian and
            Roei Herzig and Trevor Darrell},
  title = {Unsupervised Universal Image Segmentation},
  booktitle = CVPR,
  pages = {22744--22754},
  year = {2024},
  url = {https://openaccess.thecvf.com/content/CVPR2024/html/Niu_Unsupervised_Universal_Image_Segmentation_CVPR_2024_paper.html}
}

@inproceedings{hahn2025cups,
  author = {Oliver Hahn and Christoph Reich and Nikita Araslanov and
            Daniel Cremers and Christian Rupprecht and Stefan Roth},
  title = {Scene-Centric Unsupervised Panoptic Segmentation},
  booktitle = CVPR,
  pages = {24485--24495},
  year = {2025},
  url = {https://openaccess.thecvf.com/content/CVPR2025/html/Hahn_Scene-Centric_Unsupervised_Panoptic_Segmentation_CVPR_2025_paper.html}
}

@inproceedings{cuttano2026insid3,
  author = {Claudia Cuttano and Gabriele Trivigno and Christoph Reich and
            Daniel Cremers and Carlo Masone and Stefan Roth},
  title = {{INSID3}: Training-Free In-Context Segmentation with {DINOv3}},
  booktitle = CVPR,
  year = {2026},
  url = {https://openaccess.thecvf.com/content/CVPR2026/papers/Cuttano_INSID3_Training-Free_In-Context_Segmentation_with_DINOv3_CVPR_2026_paper.pdf}
}

@inproceedings{liu2024groundingdino,
  author = {Shilong Liu and Zhaoyang Zeng and Tianhe Ren and Feng Li and
            Hao Zhang and Jie Yang and Qing Jiang and Chunyuan Li and
            Jianwei Yang and Hang Su and Jun Zhu and Lei Zhang},
  title = {Grounding {DINO}: Marrying {DINO} with Grounded Pre-Training for
           Open-Set Object Detection},
  booktitle = ECCV,
  year = {2024},
  url = {https://www.ecva.net/papers/eccv_2024/papers_ECCV/papers/06319.pdf}
}

@inproceedings{robicheaux2025rf100vl,
  author = {Peter Robicheaux and Matvei Popov and Anish Madan and
            Isaac Robinson and Joseph Nelson and Deva Ramanan and Neehar Peri},
  title = {{Roboflow100-VL}: A Multi-Domain Object Detection Benchmark for
           Vision-Language Models},
  booktitle = {Advances in Neural Information Processing Systems, Datasets and
               Benchmarks Track},
  year = {2025},
  url = {https://proceedings.neurips.cc/paper_files/paper/2025/file/1013f8ff40a194f3f12a6bcc5221bb34-Paper-Datasets_and_Benchmarks_Track.pdf}
}
}

\clearpage
\appendix
\clearpage

\renewcommand{\topfraction}{0.95}
\renewcommand{\bottomfraction}{0.90}
\renewcommand{\textfraction}{0.05}
\renewcommand{\floatpagefraction}{0.80}
\renewcommand{\dbltopfraction}{0.95}
\renewcommand{\dblfloatpagefraction}{0.80}
\setcounter{topnumber}{4}
\setcounter{bottomnumber}{3}
\setcounter{totalnumber}{6}
\setcounter{dbltopnumber}{3}

\section{Supplementary Experiments}
\label{sec:supplementary-experiments}

\subsection{MINDI training and frozen-probe configuration}
\label{sec:supp-mindi-configuration}

All evaluated MINDI variants follow the same training and frozen-probe design.
The student and frozen teacher start from the corresponding pretrained
backbone; COCO supplies source instance supervision, and no target-dataset
fine-tuning is performed. The semantic projector is used only for training and
is discarded with the teacher. Table~\ref{tab:nominal-mindi-b16} gives the full
reference configuration for MINDI-B/16, while
Table~\ref{tab:mindi-variant-training} lists architecture-dependent settings
for every evaluated variant. All backbone-training runs use seed 42.

\begin{table*}[t]
  \centering
  \caption{\textbf{Nominal MINDI-B/16 training and frozen-probe configuration
  used by the main experiments.} The effective batch size is the sum across
  four distributed workers. Equal loss coefficients mean that the reported
  objective is exactly the sum of semantic distillation and instance
  contrast. Frozen probes do not update the backbone.}
  \label{tab:nominal-mindi-b16}
  \setlength{\tabcolsep}{5pt}
  \renewcommand{\arraystretch}{1.06}
  \begin{tabular}{@{}p{0.19\textwidth}p{0.28\textwidth}p{0.45\textwidth}@{}}
    \toprule
    Component & Hyperparameter & Nominal setting \\
    \midrule
    Backbone
      & Student and teacher
      & DINOv3 ViT-B/16; both initialized from the same pretrained weights;
        teacher frozen \\
    Representation
      & Output organization
      & 768 coordinates split into the first 384 semantic and last 384
        instance coordinates \\
    Semantic projector
      & Architecture
      & Linear $384\!\rightarrow\!768$ map, discarded after training \\
    Training data
      & Images and annotations
      & COCO train2017 instance masks; crowd and empty annotations ignored \\
    Validation
      & Checkpoint selection
      & COCO val2017; checkpoint with minimum total validation loss \\
    Input
      & Spatial processing
      & RGB image resized to $768\!\times\!768$ by bilinear interpolation,
        then ImageNet mean and standard-deviation normalization \\
    Patch assignment
      & Grid and purity $q$
      & $48\!\times\!48$ patch grid; assign a patch to the maximum-coverage
        non-crowd mask only when coverage is at least $q=0.8$ \\
    Instance sampling
      & Patch budget $M$
      & At most $M=32$ uniformly sampled patches per instance; retain images
        with at least two instances represented by at least two patches each \\
    Image sampling
      & Category-aware mixture
      & Sampling with replacement; $70\%$ same-category multi-instance images
        and $30\%$ other multi-instance images \\
    Instance objective
      & Temperature and pair weighting
      & $\tau=0.1$; same-category, different-instance negatives weighted by
        $\rho=3$; all pairs formed within an image \\
    Semantic objective
      & Distillation population
      & MSE plus cosine alignment over all patches of the same images eligible
        for the instance objective \\
    Joint objective
      & Loss coefficients
      & Semantic distillation, instance contrast, MSE, and cosine coefficients
        all equal to $1$ \\
    Optimizer
      & Algorithm, learning rate, decay
      & AdamW; peak learning rate $10^{-4}$; weight decay $0.05$ \\
    Schedule
      & Warmup and decay
      & 500 successful optimizer updates of linear warmup followed by cosine
        decay; empty batches do not advance the schedule \\
    Training duration
      & Epochs and batch
      & 20 epochs; four images per GPU on four GPUs, giving effective batch
        size 16; no gradient accumulation \\
    Numerical settings
      & Precision and seed
      & Automatic mixed precision; activation checkpointing; random seed 42 \\
    \midrule
    \multicolumn{3}{@{}l}{\textit{Frozen-probe evaluation}} \\
    \addlinespace[1pt]
    Backbone features
      & Update policy
      & Frozen; use the same $768\!\times\!768$ input processing and
        $48\!\times\!48$ patch grid specified above \\
    Semantic probe
      & Coordinates and statistics
      & First 384 coordinates; per-class mean and coordinate-wise population
        variance estimated from the support set \\
    Semantic probe
      & Distance and regularization
      & Diagonal Mahalanobis distance; $10^{-4}$ added to each coordinate
        variance \\
    Instance probe
      & Coordinates and clustering
      & Last 384 coordinates; $K$-means with
        $n_{\mathrm{init}}=1$ \\
    \bottomrule
  \end{tabular}
\end{table*}

The variants share the data construction, objectives, sampling, optimizer,
schedule form, and checkpoint-selection rule in
Table~\ref{tab:nominal-mindi-b16}. The DINOv2-B/14 input is
$784\!\times\!784$ so each spatial dimension is divisible by its patch size.

\begin{table*}[t]
  \centering
  \caption{\textbf{Architecture-dependent training settings for the MINDI
  variants evaluated in the main paper.} Batch denotes images per GPU; the
  global batch is summed across four distributed workers.  Semantic and
  instance dimensions partition the fixed-width backbone output equally.
  The table reports only the architecture-dependent quantities needed to
  interpret the evaluated representations.}
  \label{tab:mindi-variant-training}
  \setlength{\tabcolsep}{5pt}
  \renewcommand{\arraystretch}{1.05}
  \resizebox{\textwidth}{!}{%
  \begin{tabular}{@{}llcccccccc@{}}
    \toprule
    Foundation model & Architecture & Width & Sem. dim. & Inst. dim. & Input &
      Grid & Batch & Global batch & Peak LR \\
    \midrule
    DINOv2~\cite{oquab2024dinov2} & ViT-B/14 & 768 & 384 & 384 & 784 &
      $56\!\times\!56$ & 4 & 16 & $2\!\times\!10^{-5}$ \\
    DINOv3~\cite{simeoni2025dinov3} & ViT-S/16 & 384 & 192 & 192 & 768 &
      $48\!\times\!48$ & 4 & 16 & $10^{-4}$ \\
    DINOv3~\cite{simeoni2025dinov3} & ViT-B/16 & 768 & 384 & 384 & 768 &
      $48\!\times\!48$ & 4 & 16 & $10^{-4}$ \\
    DINOv3~\cite{simeoni2025dinov3} & ViT-L/16 & 1024 & 512 & 512 & 768 &
      $48\!\times\!48$ & 2 & 8 & $10^{-5}$ \\
    \bottomrule
  \end{tabular}}
\end{table*}
\subsection{Semantic prototype-distance comparison}
\label{sec:supp-semantic-distance}

\paragraph{Experimental setting.}
Table~\ref{tab:supp-semantic-distance} compares the three closed-form
prototype distances evaluated during the frozen semantic probe with a learned
linear probe. All rows freeze the backbone and use the same semantic
coordinates and labeled image splits. The linear probe is a multinomial affine
classifier trained with cross-entropy for 30 epochs.
Across all representations and datasets, we use AdamW with learning rate $3\!\times\!10^{-3}$, weight decay $0.01$,
and minibatches of 1,024 patches.

\begin{table*}[t]
  \centering
  \caption{\textbf{Frozen semantic segmentation across prototype methods and a
  linear probe.} Values are foreground mIoU in percent. ADE-U restricts ADE20K to
  its 74 COCO-unseen instance categories. LVIS-C and LVIS-D denote the complete
  and COCO-train-disjoint LVIS-novel cohorts. The iSAID entries are means over
  ten 20-shot episodes. Dashes indicate unmeasured cosine and Euclidean
  LVIS-D entries. Bold denotes the best evaluated probe for
  each representation and cohort.}
  \label{tab:supp-semantic-distance}
  \setlength{\tabcolsep}{2.5pt}
  \renewcommand{\arraystretch}{1.04}
  \resizebox{0.85\textwidth}{!}{%
  \begin{tabular}{@{}llcccccccc@{}}
    \toprule
    Representation & Probe & COCO & VOC & City. & ADE & ADE-U & LVIS-C & LVIS-D & iSAID \\
    \midrule
    DINOv3-L/16~\cite{simeoni2025dinov3} & Cosine & 41.8 & 67.1 & 63.0 & 38.9 & 36.5 & 11.1 & -- & 42.3 \\
    DINOv3-L/16~\cite{simeoni2025dinov3} & Euclidean & 46.8 & 70.7 & 64.1 & 40.0 & 37.8 & 12.6 & -- & 47.7 \\
    DINOv3-L/16~\cite{simeoni2025dinov3} & Mahalanobis & \textbf{56.8} & \textbf{75.8} & 68.3 & 43.8 & \textbf{42.8} & \textbf{20.7} & \textbf{18.8} & \textbf{58.4} \\
    DINOv3-L/16~\cite{simeoni2025dinov3} & Linear probe & 41.6 & 73.1 & \textbf{68.5} & \textbf{44.4} & 42.3 & 11.7 & 10.5 & 49.9 \\
    \addlinespace[2pt]
    \mindirow \mindi{}-L/16 & Cosine & 41.4 & 66.1 & 62.0 & 37.4 & 35.1 & 9.6 & -- & 35.6 \\
    \mindirow \mindi{}-L/16 & Euclidean & 46.9 & 72.1 & 63.2 & 38.6 & 36.5 & 10.3 & -- & 37.9 \\
    \mindirow \mindi{}-L/16 & Mahalanobis & \textbf{58.8} & \textbf{78.4} & \textbf{67.6} & 42.3 & \textbf{41.1} & \textbf{17.2} & \textbf{15.9} & \textbf{46.8} \\
    \mindirow \mindi{}-L/16 & Linear probe & 43.5 & 73.7 & 67.1 & \textbf{42.7} & 40.7 & 9.5 & 8.4 & 40.0 \\
    \bottomrule
  \end{tabular}}
\end{table*}

\paragraph{Results.}
Diagonal-Mahalanobis prototypes outperform the linear probe on 13 of 16
representation--cohort comparisons, including every LVIS-novel and iSAID
setting, motivating their use as our primary frozen semantic probe. The
semantic-preservation pattern is stable across probes. With Mahalanobis prototypes,
the MINDI-minus-DINO difference is positive on COCO and VOC, modestly negative
on Cityscapes and both ADE20K cohorts, and more negative on LVIS novel and
iSAID. The
linear probe preserves the same behavior on all eight cohorts. Thus,
the observed semantic-preservation pattern is not specific to nearest-prototype
assignment.

Table~\ref{tab:supp-semantic-overview} reports the selected
diagonal-Mahalanobis scores for all evaluated MINDI variants and baselines.

\begin{table*}[p]
  \centering
  \caption{\textbf{Consolidated frozen semantic segmentation results.}
  Values are foreground mIoU using diagonal-Mahalanobis prototypes. ADE-U
  restricts ADE20K to its 74 COCO-unseen instance categories. LVIS-C and
  LVIS-D denote the complete and COCO-train-disjoint LVIS-novel cohorts,
  respectively. iSAID values are means over ten 20-shot episodes. All values
  are percentages; bold denotes the better score within each original-DINO/
  MINDI pair.}
  \label{tab:supp-semantic-overview}
  \setlength{\tabcolsep}{3.0pt}
  \resizebox{0.85\textwidth}{!}{%
  \begin{tabular}{@{}llrrrrrrrr@{}}
    \toprule
    Representation & Arch. & COCO & VOC & City. & ADE & ADE-U & LVIS-C & LVIS-D & iSAID \\
    \midrule
    TIPSv2~\cite{cao2026tipsv2} & ViT-B/14 & 46.5 & 65.9 & 49.6 & 39.1 & 36.8 & 13.8 & 13.2 & 43.1 \\
    V-JEPA~2.1~\cite{murlabadia2026vjepa21} & ViT-B/16 & 24.6 & 33.2 & 34.5 & 22.3 & 19.2 & 4.2 & 4.2 & 21.2 \\
    \addlinespace[1pt]
    DINOv2~\cite{oquab2024dinov2} & ViT-B/14 & 42.3 & \textbf{63.8} & 51.2 & \textbf{33.1} & \textbf{31.1} & \textbf{10.3} & \textbf{9.5} & \textbf{40.1} \\
    \mindirow \mindi{} & ViT-B/14 & \textbf{42.7} & 62.2 & \textbf{51.9} & 32.3 & 30.4 & 8.9 & 8.2 & 36.8 \\
    \addlinespace[1pt]
    DINOv3~\cite{simeoni2025dinov3} & ConvNeXt-B & 45.0 & 59.5 & \textbf{57.9} & \textbf{37.1} & \textbf{35.5} & \textbf{15.3} & \textbf{13.8} & \textbf{30.7} \\
    \mindirow \mindi{} & ConvNeXt-B & \textbf{46.8} & \textbf{65.4} & 57.9 & 34.9 & 32.6 & 9.3 & 8.7 & 18.1 \\
    \addlinespace[1pt]
    DINOv3~\cite{simeoni2025dinov3} & ViT-S/16 & \textbf{46.2} & \textbf{69.9} & \textbf{55.8} & \textbf{36.1} & \textbf{33.9} & \textbf{10.8} & \textbf{11.2} & \textbf{42.6} \\
    \mindirow \mindi{} & ViT-S/16 & 44.0 & 66.4 & 48.4 & 31.7 & 28.2 & 7.4 & 7.4 & 33.1 \\
    \addlinespace[1pt]
    DINOv3~\cite{simeoni2025dinov3} & ViT-B/16 & \textbf{53.9} & \textbf{74.7} & \textbf{65.8} & \textbf{41.9} & \textbf{40.1} & \textbf{16.4} & \textbf{15.1} & \textbf{48.2} \\
    \mindirow \mindi{} & ViT-B/16 & 51.9 & 69.5 & 55.6 & 37.4 & 34.9 & 10.3 & 10.1 & 33.2 \\
    \addlinespace[1pt]
    DINOv3~\cite{simeoni2025dinov3} & ViT-L/16 & 56.8 & 75.8 & \textbf{68.3} & \textbf{43.8} & \textbf{42.8} & \textbf{20.7} & \textbf{18.8} & \textbf{58.4} \\
    \mindirow \mindi{} & ViT-L/16 & \textbf{58.8} & \textbf{78.4} & 67.6 & 42.3 & 41.1 & 17.2 & 15.9 & 46.8 \\
    \bottomrule
  \end{tabular}}
\end{table*}

\subsection{Transfer beyond COCO supervision}
\label{sec:supp-transfer-beyond-coco}

This section consolidates category- and image-transfer analyses beyond the
COCO mask supervision used to train MINDI. We first isolate COCO-unseen
ADE20K categories, then compare complete and COCO-train-disjoint LVIS-novel
evaluation cohorts.

\subsubsection{COCO-unseen ADE20K categories}
\label{sec:supp-ade20k-unseen}

The main paper evaluates all 100 ADE20K instance categories, 74 of which are
absent from the COCO training taxonomy. Table~\ref{tab:supp-instance-ade20k}
contrasts the complete 100-category evaluation with the 74-category unseen
subset. It reports oracle masks and the selected diagonal-Mahalanobis
prototype masks. Semantic mIoU for both category cohorts is consolidated in
Table~\ref{tab:supp-semantic-overview}, while
Table~\ref{tab:supp-semantic-distance} separately studies prototype-distance
sensitivity.

\subsubsection{LVIS-novel categories: complete and image-disjoint evaluation}
\label{sec:supp-lvis-novel-coco-disjoint}

The main paper uses a strict image-disjoint LVIS-novel evaluation because LVIS
and COCO share images. We exclude every LVIS validation image whose image ID
occurs in COCO train2017, while retaining exactly the same LVIS-novel category
definition and oracle-mask, oracle-$K$, per-class $K$-means protocol. We also
report the complete LVIS-v1 validation cohort for reference.

Instance metrics are reaggregated from saved per-image/category rows, without
new inference or clustering. The DINOv3 disjoint cohort contains 2,588 images,
3,445 multi-instance groups, and 1,326 touching groups; DINOv2 retains 2,678,
3,712, and 1,406 because its patch grid preserves a different set of small
instances. For semantic mIoU, we reran frozen inference on the 4,809 disjoint
query images while keeping support prototypes and Mahalanobis parameters fixed.

Tables~\ref{tab:supp-semantic-overview} and
\ref{tab:supp-instance-lvis-novel} show that the image-disjoint findings persist
across transformer and convolutional backbones. They confirm transfer beyond
images used for COCO mask supervision.

\subsection{Cross-architecture transfer to ConvNeXt}
\label{sec:supp-convnext-transfer}

\paragraph{Experimental setting.}
To test whether complementary semantic and instance coordinates depend on a
transformer token architecture, we apply the same evaluation to DINOv3
ConvNeXt-B. The dense output has 1,024 coordinates, split evenly into 512
semantic and 512 instance coordinates for \mindi{}. Consolidated semantic
results, including the two LVIS-novel cohorts, appear in
Table~\ref{tab:supp-semantic-overview}; the per-dataset tables below report
the corresponding oracle- and predicted-mask instance results.

\paragraph{Results.}
The instance gains are consistent on every benchmark, ranging from 8.5 ARI
points on iSAID to 60.6 points on Pascal VOC. Semantic quality is preserved or
improved on COCO, Pascal VOC, and Cityscapes, while ADE20K, LVIS novel, and
iSAID reveal increasing semantic loss under category and domain shift. Thus,
the instance-geometry benefit extends beyond ViTs, but the convolutional model
also exposes a semantic-robustness limitation on the most shifted targets.

\subsection{Complete and touching-instance generalization metrics}
\label{sec:supp-instance-generalization-complete}

The main paper uses ARI as its primary measure of instance separability. Here
we additionally report Hungarian-matched mIoU (m-mIoU) for every model and dataset.
ARI measures partition agreement, whereas m-mIoU measures spatial overlap
after matching.  Each dataset table contrasts oracle semantic support with predicted
diagonal-Mahalanobis prototype masks while retaining oracle-$K$ and per-class
$K$-means.  Touching ARI (T-ARI) and Touching m-mIoU (T-mIoU) use the nested subset containing a same-category
touching pair.
Two instances are considered touching when their original-resolution masks
overlap or are adjacent under 8-neighbor pixel connectivity.
Tables~\ref{tab:supp-instance-coco}--\ref{tab:supp-instance-isaid} report
the corresponding results for COCO, Pascal VOC, Cityscapes, ADE20K, LVIS
novel, and iSAID, respectively.

\begin{table*}[p]
  \centering
  \caption{\textbf{Instance structure on COCO.} Predicted semantic masks
  use diagonal-Mahalanobis prototypes. T-ARI and T-mIoU restrict evaluation to
  groups containing same-category touching instances. m-mIoU and T-mIoU use
  Hungarian matching. Oracle-$K$ and per-class $K$-means are used throughout.
  All values are percentages; bold denotes the better score within each
  original-DINO/MINDI pair.}
  \label{tab:supp-instance-coco}
  \setlength{\tabcolsep}{3.1pt}
  \resizebox{0.85\textwidth}{!}{%
  \begin{tabular}{@{}llrrrrrrrr@{}}
    \toprule
    Method & Arch. & \multicolumn{4}{c}{Oracle semantic masks} &
    \multicolumn{4}{c}{Predicted semantic masks} \\
    \cmidrule(lr){3-6}\cmidrule(lr){7-10}
    & & ARI & T-ARI & m-mIoU & T-mIoU & ARI & T-ARI & m-mIoU & T-mIoU \\
    \midrule
    TIPSv2~\cite{cao2026tipsv2} & ViT-B/14 & 26.1 & 22.4 & 44.5 & 36.8 & 26.4 & 24.5 & 26.2 & 24.8 \\
    V-JEPA~2.1~\cite{murlabadia2026vjepa21} & ViT-B/16 & 13.4 & 12.0 & 38.4 & 32.1 & 14.8 & 13.8 & 17.7 & 17.3 \\
    \addlinespace[1pt]
    DINOv2~\cite{oquab2024dinov2} & ViT-B/14 & 27.8 & 22.6 & 43.4 & 34.2 & 29.3 & 24.9 & 24.1 & 22.3 \\
    \mindirow \mindi{} & ViT-B/14 & \textbf{85.6} & \textbf{81.1} & \textbf{86.1} & \textbf{80.1} & \textbf{81.1} & \textbf{80.0} & \textbf{45.0} & \textbf{47.1} \\
    \addlinespace[1pt]
    DINOv3~\cite{simeoni2025dinov3} & ConvNeXt-B & 36.5 & 28.9 & 52.6 & 42.7 & 32.7 & 27.7 & 27.8 & 26.5 \\
    \mindirow \mindi{} & ConvNeXt-B & \textbf{86.1} & \textbf{82.3} & \textbf{87.9} & \textbf{83.0} & \textbf{79.0} & \textbf{78.2} & \textbf{50.9} & \textbf{53.0} \\
    \addlinespace[1pt]
    DINOv3~\cite{simeoni2025dinov3} & ViT-S/16 & 42.6 & 34.5 & 53.5 & 43.0 & 35.5 & 32.6 & 30.9 & 28.7 \\
    \mindirow \mindi{} & ViT-S/16 & \textbf{84.2} & \textbf{79.1} & \textbf{85.2} & \textbf{78.7} & \textbf{71.3} & \textbf{72.3} & \textbf{47.3} & \textbf{48.9} \\
    \addlinespace[1pt]
    DINOv3~\cite{simeoni2025dinov3} & ViT-B/16 & 45.2 & 37.2 & 55.3 & 44.9 & 40.7 & 35.4 & 33.3 & 30.2 \\
    \mindirow \mindi{} & ViT-B/16 & \textbf{85.2} & \textbf{80.4} & \textbf{86.0} & \textbf{79.7} & \textbf{71.2} & \textbf{72.2} & \textbf{48.4} & \textbf{49.5} \\
    \addlinespace[1pt]
    DINOv3~\cite{simeoni2025dinov3} & ViT-L/16 & 38.5 & 32.0 & 50.9 & 41.3 & 34.8 & 31.6 & 31.4 & 28.8 \\
    \mindirow \mindi{} & ViT-L/16 & \textbf{87.2} & \textbf{83.5} & \textbf{88.0} & \textbf{83.2} & \textbf{72.7} & \textbf{72.8} & \textbf{50.1} & \textbf{50.4} \\
    \bottomrule
  \end{tabular}}
\end{table*}

\begin{table*}[p]
  \centering
  \caption{\textbf{Instance structure on Pascal VOC.} Predicted semantic masks
  use diagonal-Mahalanobis prototypes. T-ARI and T-mIoU restrict evaluation to
  groups containing same-category touching instances. m-mIoU and T-mIoU use
  Hungarian matching. Oracle-$K$ and per-class $K$-means are used throughout.
  All values are percentages; bold denotes the better score within each
  original-DINO/MINDI pair.}
  \label{tab:supp-instance-voc}
  \setlength{\tabcolsep}{3.1pt}
  \resizebox{0.85\textwidth}{!}{%
  \begin{tabular}{@{}llrrrrrrrr@{}}
    \toprule
    Method & Arch. & \multicolumn{4}{c}{Oracle semantic masks} &
    \multicolumn{4}{c}{Predicted semantic masks} \\
    \cmidrule(lr){3-6}\cmidrule(lr){7-10}
    & & ARI & T-ARI & m-mIoU & T-mIoU & ARI & T-ARI & m-mIoU & T-mIoU \\
    \midrule
    TIPSv2~\cite{cao2026tipsv2} & ViT-B/14 & 23.8 & 20.1 & 46.3 & 41.4 & 25.1 & 22.7 & 31.4 & 31.0 \\
    V-JEPA~2.1~\cite{murlabadia2026vjepa21} & ViT-B/16 & 10.4 & 8.0 & 38.8 & 34.1 & 10.7 & 11.8 & 18.1 & 17.7 \\
    \addlinespace[1pt]
    DINOv2~\cite{oquab2024dinov2} & ViT-B/14 & 24.5 & 18.0 & 44.7 & 38.0 & 26.3 & 21.1 & 29.8 & 29.2 \\
    \mindirow \mindi{} & ViT-B/14 & \textbf{91.5} & \textbf{86.1} & \textbf{92.9} & \textbf{87.7} & \textbf{89.5} & \textbf{88.1} & \textbf{54.5} & \textbf{58.4} \\
    \addlinespace[1pt]
    DINOv3~\cite{simeoni2025dinov3} & ConvNeXt-B & 30.8 & 22.9 & 51.4 & 43.9 & 26.5 & 19.8 & 29.6 & 27.6 \\
    \mindirow \mindi{} & ConvNeXt-B & \textbf{91.3} & \textbf{85.7} & \textbf{93.2} & \textbf{88.4} & \textbf{85.1} & \textbf{84.4} & \textbf{56.2} & \textbf{59.9} \\
    \addlinespace[1pt]
    DINOv3~\cite{simeoni2025dinov3} & ViT-S/16 & 34.5 & 24.4 & 51.8 & 43.2 & 30.5 & 25.5 & 35.3 & 33.8 \\
    \mindirow \mindi{} & ViT-S/16 & \textbf{89.1} & \textbf{82.9} & \textbf{91.3} & \textbf{85.1} & \textbf{73.5} & \textbf{76.9} & \textbf{55.6} & \textbf{60.0} \\
    \addlinespace[1pt]
    DINOv3~\cite{simeoni2025dinov3} & ViT-B/16 & 39.7 & 30.7 & 55.0 & 46.9 & 37.6 & 30.3 & 38.3 & 36.0 \\
    \mindirow \mindi{} & ViT-B/16 & \textbf{90.8} & \textbf{85.5} & \textbf{92.7} & \textbf{87.2} & \textbf{74.3} & \textbf{81.2} & \textbf{55.3} & \textbf{59.6} \\
    \addlinespace[1pt]
    DINOv3~\cite{simeoni2025dinov3} & ViT-L/16 & 32.0 & 22.9 & 50.1 & 42.0 & 31.7 & 23.9 & 37.1 & 34.9 \\
    \mindirow \mindi{} & ViT-L/16 & \textbf{92.8} & \textbf{88.1} & \textbf{94.5} & \textbf{90.4} & \textbf{81.6} & \textbf{83.4} & \textbf{62.4} & \textbf{66.0} \\
    \bottomrule
  \end{tabular}}
\end{table*}

\begin{table*}[p]
  \centering
  \caption{\textbf{Instance structure on Cityscapes.} Predicted semantic masks
  use diagonal-Mahalanobis prototypes. T-ARI and T-mIoU restrict evaluation to
  groups containing same-category touching instances. m-mIoU and T-mIoU use
  Hungarian matching. Oracle-$K$ and per-class $K$-means are used throughout.
  All values are percentages; bold denotes the better score within each
  original-DINO/MINDI pair.}
  \label{tab:supp-instance-cityscapes}
  \setlength{\tabcolsep}{3.1pt}
  \resizebox{0.85\textwidth}{!}{%
  \begin{tabular}{@{}llrrrrrrrr@{}}
    \toprule
    Method & Arch. & \multicolumn{4}{c}{Oracle semantic masks} &
    \multicolumn{4}{c}{Predicted semantic masks} \\
    \cmidrule(lr){3-6}\cmidrule(lr){7-10}
    & & ARI & T-ARI & m-mIoU & T-mIoU & ARI & T-ARI & m-mIoU & T-mIoU \\
    \midrule
    TIPSv2~\cite{cao2026tipsv2} & ViT-B/14 & 29.6 & 24.2 & 44.6 & 35.2 & 28.6 & 25.2 & 23.3 & 22.1 \\
    V-JEPA~2.1~\cite{murlabadia2026vjepa21} & ViT-B/16 & 12.7 & 10.0 & 37.6 & 29.5 & 13.2 & 11.7 & 21.2 & 20.1 \\
    \addlinespace[1pt]
    DINOv2~\cite{oquab2024dinov2} & ViT-B/14 & 24.5 & 21.7 & 37.5 & 29.8 & 26.6 & 22.3 & 21.2 & 19.3 \\
    \mindirow \mindi{} & ViT-B/14 & \textbf{83.8} & \textbf{79.6} & \textbf{83.5} & \textbf{78.0} & \textbf{81.1} & \textbf{79.7} & \textbf{43.6} & \textbf{46.3} \\
    \addlinespace[1pt]
    DINOv3~\cite{simeoni2025dinov3} & ConvNeXt-B & 44.7 & 35.3 & 56.5 & 45.4 & 44.5 & 39.1 & 33.0 & 31.7 \\
    \mindirow \mindi{} & ConvNeXt-B & \textbf{92.8} & \textbf{89.8} & \textbf{92.0} & \textbf{87.6} & \textbf{86.5} & \textbf{85.9} & \textbf{53.8} & \textbf{56.6} \\
    \addlinespace[1pt]
    DINOv3~\cite{simeoni2025dinov3} & ViT-S/16 & 37.7 & 30.2 & 47.3 & 37.5 & 31.4 & 27.8 & 26.5 & 24.8 \\
    \mindirow \mindi{} & ViT-S/16 & \textbf{84.2} & \textbf{79.9} & \textbf{84.6} & \textbf{79.3} & \textbf{62.7} & \textbf{62.2} & \textbf{37.6} & \textbf{39.4} \\
    \addlinespace[1pt]
    DINOv3~\cite{simeoni2025dinov3} & ViT-B/16 & 41.7 & 33.8 & 49.8 & 39.6 & 37.9 & 33.7 & 29.0 & 27.1 \\
    \mindirow \mindi{} & ViT-B/16 & \textbf{84.3} & \textbf{80.5} & \textbf{84.0} & \textbf{78.6} & \textbf{74.0} & \textbf{74.2} & \textbf{45.5} & \textbf{49.2} \\
    \addlinespace[1pt]
    DINOv3~\cite{simeoni2025dinov3} & ViT-L/16 & 37.8 & 32.4 & 46.8 & 37.8 & 36.6 & 34.3 & 28.4 & 26.1 \\
    \mindirow \mindi{} & ViT-L/16 & \textbf{87.3} & \textbf{84.7} & \textbf{87.0} & \textbf{83.0} & \textbf{79.0} & \textbf{81.5} & \textbf{49.6} & \textbf{51.8} \\
    \bottomrule
  \end{tabular}}
\end{table*}

\begin{table*}[p]
  \centering
  \caption{\textbf{Instance structure across ADE20K evaluation variants.}
  Predicted semantic masks use diagonal-Mahalanobis prototypes. T-ARI and
  T-mIoU restrict evaluation to groups containing same-category
  touching instances. m-mIoU and T-mIoU use Hungarian matching. Oracle-$K$ and
  per-class $K$-means are used throughout. The unseen panel contains the 74 of 100 instance categories absent from the COCO supervision taxonomy. All values are percentages;
  bold denotes the better score within each original-DINO/MINDI pair.}
  \label{tab:supp-instance-ade20k}
  \setlength{\tabcolsep}{2.5pt}
  \resizebox{0.85\textwidth}{!}{%
  \begin{tabular}{@{}llrrrrrrrr@{}}
    \toprule
    Method & Arch. & \multicolumn{4}{c}{Oracle semantic masks} &
    \multicolumn{4}{c}{Predicted semantic masks} \\
    \cmidrule(lr){3-6}\cmidrule(lr){7-10}
    & & ARI & T-ARI & m-mIoU & T-mIoU & ARI & T-ARI & m-mIoU & T-mIoU \\
    \midrule
    \multicolumn{10}{l}{\textit{All 100 instance categories}} \\
    TIPSv2~\cite{cao2026tipsv2} & ViT-B/14 & 26.6 & 23.4 & 47.3 & 38.3 & 26.0 & 24.4 & 24.6 & 23.2 \\
    V-JEPA~2.1~\cite{murlabadia2026vjepa21} & ViT-B/16 & 17.5 & 14.8 & 43.8 & 35.4 & 19.3 & 16.7 & 19.6 & 19.1 \\
    \addlinespace[1pt]
    DINOv2~\cite{oquab2024dinov2} & ViT-B/14 & 30.1 & 23.3 & 47.1 & 35.0 & 33.2 & 27.0 & 23.2 & 21.1 \\
    \mindirow \mindi{} & ViT-B/14 & \textbf{77.3} & \textbf{69.7} & \textbf{80.6} & \textbf{71.5} & \textbf{72.3} & \textbf{69.7} & \textbf{35.9} & \textbf{38.0} \\
    \addlinespace[1pt]
    DINOv3~\cite{simeoni2025dinov3} & ConvNeXt-B & 46.3 & 35.2 & 61.3 & 48.6 & 43.3 & 34.7 & 31.8 & 28.7 \\
    \mindirow \mindi{} & ConvNeXt-B & \textbf{79.2} & \textbf{68.6} & \textbf{84.0} & \textbf{73.8} & \textbf{70.6} & \textbf{65.2} & \textbf{41.5} & \textbf{41.2} \\
    \addlinespace[1pt]
    DINOv3~\cite{simeoni2025dinov3} & ViT-S/16 & 50.8 & 39.9 & 61.0 & 46.9 & 44.4 & 37.3 & 31.7 & 28.8 \\
    \mindirow \mindi{} & ViT-S/16 & \textbf{81.4} & \textbf{73.0} & \textbf{83.5} & \textbf{73.8} & \textbf{67.4} & \textbf{64.8} & \textbf{39.2} & \textbf{40.4} \\
    \addlinespace[1pt]
    DINOv3~\cite{simeoni2025dinov3} & ViT-B/16 & 54.4 & 42.2 & 63.2 & 48.3 & 50.3 & 41.4 & 35.6 & 32.3 \\
    \mindirow \mindi{} & ViT-B/16 & \textbf{81.7} & \textbf{74.0} & \textbf{84.0} & \textbf{74.6} & \textbf{70.2} & \textbf{68.5} & \textbf{42.8} & \textbf{44.4} \\
    \addlinespace[1pt]
    DINOv3~\cite{simeoni2025dinov3} & ViT-L/16 & 45.6 & 36.4 & 57.6 & 44.4 & 42.6 & 36.3 & 33.6 & 30.2 \\
    \mindirow \mindi{} & ViT-L/16 & \textbf{74.3} & \textbf{72.6} & \textbf{79.2} & \textbf{74.1} & \textbf{65.6} & \textbf{66.0} & \textbf{43.8} & \textbf{45.6} \\
    \midrule
    \multicolumn{10}{l}{\textit{74 COCO-unseen instance categories}} \\
    TIPSv2~\cite{cao2026tipsv2} & ViT-B/14 & 25.5 & 23.4 & 48.0 & 40.2 & 24.9 & 23.9 & 24.7 & 23.7 \\
    V-JEPA~2.1~\cite{murlabadia2026vjepa21} & ViT-B/16 & 19.5 & 18.3 & 46.3 & 39.1 & 21.3 & 19.4 & 19.8 & 19.1 \\
    \addlinespace[1pt]
    DINOv2~\cite{oquab2024dinov2} & ViT-B/14 & 30.5 & 24.4 & 49.0 & 37.8 & 35.3 & 30.8 & 23.6 & 21.9 \\
    \mindirow \mindi{} & ViT-B/14 & \textbf{71.5} & \textbf{56.1} & \textbf{76.6} & \textbf{61.5} & \textbf{67.0} & \textbf{56.1} & \textbf{32.7} & \textbf{30.5} \\
    \addlinespace[1pt]
    DINOv3~\cite{simeoni2025dinov3} & ConvNeXt-B & 49.3 & 36.8 & 64.4 & 51.2 & 45.1 & 35.1 & 32.6 & 28.8 \\
    \mindirow \mindi{} & ConvNeXt-B & \textbf{73.6} & \textbf{54.4} & \textbf{80.5} & \textbf{64.4} & \textbf{63.5} & \textbf{49.7} & \textbf{38.5} & \textbf{33.1} \\
    \addlinespace[1pt]
    DINOv3~\cite{simeoni2025dinov3} & ViT-S/16 & 54.0 & 44.9 & 64.5 & 52.6 & 46.6 & 41.1 & 32.7 & 30.5 \\
    \mindirow \mindi{} & ViT-S/16 & \textbf{78.1} & \textbf{63.6} & \textbf{81.3} & \textbf{66.8} & \textbf{62.7} & \textbf{53.7} & \textbf{36.5} & \textbf{33.7} \\
    \addlinespace[1pt]
    DINOv3~\cite{simeoni2025dinov3} & ViT-B/16 & 58.0 & 47.1 & 66.9 & 53.8 & 53.0 & 44.3 & 36.8 & 34.3 \\
    \mindirow \mindi{} & ViT-B/16 & \textbf{78.1} & \textbf{64.0} & \textbf{81.7} & \textbf{67.3} & \textbf{65.0} & \textbf{55.7} & \textbf{39.7} & \textbf{36.5} \\
    \addlinespace[1pt]
    DINOv3~\cite{simeoni2025dinov3} & ViT-L/16 & 47.9 & 41.4 & 60.5 & 49.9 & 44.7 & 39.2 & 34.3 & 32.1 \\
    \mindirow \mindi{} & ViT-L/16 & \textbf{66.0} & \textbf{58.8} & \textbf{73.2} & \textbf{63.2} & \textbf{58.6} & \textbf{53.0} & \textbf{39.7} & \textbf{37.6} \\
    \bottomrule
  \end{tabular}}
\end{table*}

\begin{table*}[p]
  \centering
  \caption{\textbf{Instance structure across LVIS novel evaluation variants.}
  Predicted semantic masks use diagonal-Mahalanobis prototypes. T-ARI and
  T-mIoU restrict evaluation to groups containing same-category
  touching instances. m-mIoU and T-mIoU use Hungarian matching. Oracle-$K$ and
  per-class $K$-means are used throughout. The disjoint panel excludes every image occurring in COCO train2017. All values are percentages;
  bold denotes the better score within each original-DINO/MINDI pair.}
  \label{tab:supp-instance-lvis-novel}
  \setlength{\tabcolsep}{2.5pt}
  \resizebox{0.85\textwidth}{!}{%
  \begin{tabular}{@{}llrrrrrrrr@{}}
    \toprule
    Method & Arch. & \multicolumn{4}{c}{Oracle semantic masks} &
    \multicolumn{4}{c}{Predicted semantic masks} \\
    \cmidrule(lr){3-6}\cmidrule(lr){7-10}
    & & ARI & T-ARI & m-mIoU & T-mIoU & ARI & T-ARI & m-mIoU & T-mIoU \\
    \midrule
    \multicolumn{10}{l}{\textit{Complete validation cohort}} \\
    TIPSv2~\cite{cao2026tipsv2} & ViT-B/14 & 34.0 & 26.6 & 52.6 & 42.3 & 29.8 & 26.1 & 23.9 & 21.9 \\
    V-JEPA~2.1~\cite{murlabadia2026vjepa21} & ViT-B/16 & 23.6 & 19.2 & 48.1 & 40.1 & 28.8 & 25.0 & 17.4 & 15.9 \\
    \addlinespace[1pt]
    DINOv2~\cite{oquab2024dinov2} & ViT-B/14 & 37.1 & 27.1 & 52.1 & 38.9 & 37.6 & 29.7 & 22.2 & 18.6 \\
    \mindirow \mindi{} & ViT-B/14 & \textbf{70.9} & \textbf{59.2} & \textbf{76.2} & \textbf{63.5} & \textbf{60.3} & \textbf{53.5} & \textbf{28.0} & \textbf{25.3} \\
    \addlinespace[1pt]
    DINOv3~\cite{simeoni2025dinov3} & ConvNeXt-B & 50.5 & 39.0 & 64.4 & 53.1 & 40.3 & 33.5 & 27.7 & 25.1 \\
    \mindirow \mindi{} & ConvNeXt-B & \textbf{71.9} & \textbf{59.4} & \textbf{79.0} & \textbf{67.7} & \textbf{56.1} & \textbf{49.6} & \textbf{32.6} & \textbf{30.3} \\
    \addlinespace[1pt]
    DINOv3~\cite{simeoni2025dinov3} & ViT-S/16 & 59.9 & 47.8 & 67.8 & 54.5 & 44.0 & 38.6 & \textbf{29.0} & 26.1 \\
    \mindirow \mindi{} & ViT-S/16 & \textbf{76.9} & \textbf{66.0} & \textbf{80.6} & \textbf{68.9} & \textbf{52.4} & \textbf{48.7} & 28.4 & \textbf{27.1} \\
    \addlinespace[1pt]
    DINOv3~\cite{simeoni2025dinov3} & ViT-B/16 & 60.3 & 47.3 & 68.0 & 54.3 & 47.2 & 40.4 & \textbf{32.0} & 28.5 \\
    \mindirow \mindi{} & ViT-B/16 & \textbf{76.1} & \textbf{65.2} & \textbf{80.0} & \textbf{68.2} & \textbf{53.5} & \textbf{49.7} & 31.8 & \textbf{30.0} \\
    \addlinespace[1pt]
    DINOv3~\cite{simeoni2025dinov3} & ViT-L/16 & 53.5 & 42.8 & 63.5 & 50.8 & 42.5 & 36.6 & 32.0 & 27.8 \\
    \mindirow \mindi{} & ViT-L/16 & \textbf{71.8} & \textbf{62.4} & \textbf{77.1} & \textbf{66.1} & \textbf{51.7} & \textbf{47.4} & \textbf{34.1} & \textbf{31.0} \\
    \midrule
    \multicolumn{10}{l}{\textit{COCO-train-disjoint validation cohort}} \\
    TIPSv2~\cite{cao2026tipsv2} & ViT-B/14 & 34.5 & 28.0 & 53.5 & 44.3 & 29.5 & 26.1 & 24.4 & 22.2 \\
    V-JEPA~2.1~\cite{murlabadia2026vjepa21} & ViT-B/16 & 22.5 & 18.9 & 48.2 & 40.5 & 28.4 & 24.5 & 17.5 & 15.9 \\
    \addlinespace[1pt]
    DINOv2~\cite{oquab2024dinov2} & ViT-B/14 & 36.9 & 27.7 & 52.6 & 40.5 & 36.9 & 28.7 & 22.5 & 19.6 \\
    \mindirow \mindi{} & ViT-B/14 & \textbf{73.5} & \textbf{62.5} & \textbf{78.6} & \textbf{67.0} & \textbf{61.3} & \textbf{56.0} & \textbf{28.7} & \textbf{26.5} \\
    \addlinespace[1pt]
    DINOv3~\cite{simeoni2025dinov3} & ConvNeXt-B & 49.8 & 39.3 & 64.7 & 53.9 & 40.0 & 34.3 & 28.2 & 25.8 \\
    \mindirow \mindi{} & ConvNeXt-B & \textbf{75.3} & \textbf{63.9} & \textbf{81.8} & \textbf{71.5} & \textbf{56.7} & \textbf{49.5} & \textbf{32.7} & \textbf{30.4} \\
    \addlinespace[1pt]
    DINOv3~\cite{simeoni2025dinov3} & ViT-S/16 & 59.5 & 46.5 & 68.1 & 54.8 & 42.3 & 37.7 & \textbf{29.1} & 26.8 \\
    \mindirow \mindi{} & ViT-S/16 & \textbf{78.2} & \textbf{67.1} & \textbf{82.1} & \textbf{70.9} & \textbf{52.7} & \textbf{49.0} & 28.8 & \textbf{27.9} \\
    \addlinespace[1pt]
    DINOv3~\cite{simeoni2025dinov3} & ViT-B/16 & 59.9 & 46.4 & 68.2 & 54.7 & 45.9 & 39.3 & \textbf{32.2} & 29.2 \\
    \mindirow \mindi{} & ViT-B/16 & \textbf{77.8} & \textbf{66.3} & \textbf{81.9} & \textbf{70.3} & \textbf{53.2} & \textbf{49.4} & 32.1 & \textbf{30.8} \\
    \addlinespace[1pt]
    DINOv3~\cite{simeoni2025dinov3} & ViT-L/16 & 53.2 & 42.4 & 64.0 & 51.7 & 41.4 & 35.9 & 32.0 & 28.8 \\
    \mindirow \mindi{} & ViT-L/16 & \textbf{73.9} & \textbf{64.9} & \textbf{79.3} & \textbf{69.3} & \textbf{52.1} & \textbf{47.0} & \textbf{34.7} & \textbf{31.9} \\
    \bottomrule
  \end{tabular}}
\end{table*}

\begin{table*}[p]
  \centering
  \caption{\textbf{Instance structure on iSAID 20-shot.} Predicted semantic masks
  use diagonal-Mahalanobis prototypes. T-ARI and T-mIoU restrict evaluation to
  groups containing same-category touching instances. m-mIoU and T-mIoU use
  Hungarian matching. Oracle-$K$ and per-class $K$-means are used throughout.
  All values are percentages; bold denotes the better score within each
  original-DINO/MINDI pair. Mahalanobis-mask entries are means over ten support episodes.}
  \label{tab:supp-instance-isaid}
  \setlength{\tabcolsep}{3.1pt}
  \resizebox{0.85\textwidth}{!}{%
  \begin{tabular}{@{}llrrrrrrrr@{}}
    \toprule
    Method & Arch. & \multicolumn{4}{c}{Oracle semantic masks} &
    \multicolumn{4}{c}{Predicted semantic masks} \\
    \cmidrule(lr){3-6}\cmidrule(lr){7-10}
    & & ARI & T-ARI & m-mIoU & T-mIoU & ARI & T-ARI & m-mIoU & T-mIoU \\
    \midrule
    TIPSv2~\cite{cao2026tipsv2} & ViT-B/14 & 36.6 & 33.1 & 48.9 & 45.1 & 30.9 & 29.0 & 20.9 & 21.4 \\
    V-JEPA~2.1~\cite{murlabadia2026vjepa21} & ViT-B/16 & 25.4 & 19.1 & 44.7 & 38.1 & 20.2 & 17.1 & 13.0 & 14.0 \\
    \addlinespace[1pt]
    DINOv2~\cite{oquab2024dinov2} & ViT-B/14 & 32.3 & 30.8 & 40.9 & 39.1 & 29.8 & 29.5 & 20.1 & 20.4 \\
    \mindirow \mindi{} & ViT-B/14 & \textbf{71.9} & \textbf{70.3} & \textbf{71.7} & \textbf{70.0} & \textbf{69.2} & \textbf{69.3} & \textbf{35.4} & \textbf{36.7} \\
    \addlinespace[1pt]
    DINOv3~\cite{simeoni2025dinov3} & ConvNeXt-B & 54.1 & 45.7 & 62.5 & 55.4 & 39.9 & 36.7 & \textbf{20.6} & 21.6 \\
    \mindirow \mindi{} & ConvNeXt-B & \textbf{62.5} & \textbf{56.2} & \textbf{68.1} & \textbf{62.3} & \textbf{53.6} & \textbf{51.5} & 19.4 & \textbf{21.6} \\
    \addlinespace[1pt]
    DINOv3~\cite{simeoni2025dinov3} & ViT-S/16 & 53.9 & 52.5 & 58.0 & 56.3 & 45.1 & 44.8 & 27.0 & 27.7 \\
    \mindirow \mindi{} & ViT-S/16 & \textbf{71.2} & \textbf{69.4} & \textbf{71.6} & \textbf{69.8} & \textbf{63.9} & \textbf{63.6} & \textbf{30.8} & \textbf{31.5} \\
    \addlinespace[1pt]
    DINOv3~\cite{simeoni2025dinov3} & ViT-B/16 & 51.7 & 50.3 & 55.7 & 54.0 & 44.0 & 43.6 & 28.3 & 28.6 \\
    \mindirow \mindi{} & ViT-B/16 & \textbf{73.7} & \textbf{72.1} & \textbf{73.9} & \textbf{72.2} & \textbf{66.5} & \textbf{66.4} & \textbf{31.5} & \textbf{32.3} \\
    \addlinespace[1pt]
    DINOv3~\cite{simeoni2025dinov3} & ViT-L/16 & 44.2 & 43.2 & 50.6 & 49.0 & 40.2 & 39.9 & 28.7 & 28.7 \\
    \mindirow \mindi{} & ViT-L/16 & \textbf{75.2} & \textbf{73.7} & \textbf{76.1} & \textbf{74.5} & \textbf{71.6} & \textbf{71.5} & \textbf{40.7} & \textbf{41.5} \\
    \bottomrule
  \end{tabular}}
\end{table*}

Across datasets, the oracle-mask block isolates the large improvement in
instance geometry, while the predicted semantic mask (Mahalanobis mask) block exposes its interaction with
semantic transfer.  The touching metrics remain strong, showing that the gain
is not explained by disconnected components or semantic boundaries.

\subsection{Training-recipe and projector sensitivity}
\label{sec:supp-training-recipe}

Table~\ref{tab:training-recipe-ablation-full} extends the main-paper
training ablation and compares linear and MLP+LN projectors for both
MINDI-B/16 and MINDI-L/16. We use a linear projector by default for simplicity,
limiting projector parameters and architectural hyperparameters. The projector is
discarded at inference. Let $d_s$
denote the semantic-subspace width and $d$ the backbone width. The per-patch
MLP+LN projector comprises $\operatorname{Linear}(d_s,d)$, LayerNorm$(d)$,
GELU, and $\operatorname{Linear}(d,d)$.

No recipe dominates every metric. More semantic coordinates give the strongest
semantic preservation without an instance penalty, whereas temperature $1.0$
maximizes the four MINDI-B/16 instance metrics. Sampling controls vary only
modestly, and extra instance coordinates provide no measurable advantage. The
combined B/16 configuration reaches 69.9 semantic mIoU and 91.3 ARI,
below the 76.3 mIoU observed with the $512/256$ split and the 92.8 ARI
observed at temperature $1.0$ in separate runs. For MINDI-L/16, the
MLP+LN projector improves both semantic mIoU and instance ARI over the
linear projector.

\begin{table*}[t]
  \centering
  \caption{\textbf{Training-recipe sensitivity of MINDI on Pascal VOC.} The
  first block varies MINDI-B/16 training factors; the second compares ViT-L
  projectors. Semantic mIoU uses Mahalanobis prototypes; instance metrics use
  oracle masks, oracle-$K$ per-class $K$-means, and the instance coordinates.
  ``T'' restricts evaluation to touching groups. Projectors are discarded at
  inference. Bold marks the best result within each block.}
  \label{tab:training-recipe-ablation-full}
  \setlength{\tabcolsep}{3.2pt}
  \resizebox{\textwidth}{!}{%
  \begin{tabular}{@{}llcccccccccc@{}}
    \toprule
    Variant & Sem. projector & LR & Purity & Temp. & MSE & Cos. &
    Sem. mIoU & ARI & T-ARI & m-mIoU & T-mIoU \\
    \midrule
    \multicolumn{12}{l}{\textit{MINDI-B/16 training variants}} \\
    \mindirow Nominal MINDI-B/16 & Linear & $10^{-4}$ & 0.8 & 0.1 & \cmark & \cmark &
      69.5 & 90.8 & 85.5 & 92.7 & 87.2 \\
    LR $10^{-3}$ & Linear & $10^{-3}$ & 0.8 & 0.1 & \cmark & \cmark &
      61.8 & 88.6 & 82.8 & 91.2 & 85.3 \\
    LR $10^{-5}$ & Linear & $10^{-5}$ & 0.8 & 0.1 & \cmark & \cmark &
      74.4 & 90.5 & 84.9 & 92.8 & 87.8 \\
    Purity $0.6$ & Linear & $10^{-4}$ & 0.6 & 0.1 & \cmark & \cmark &
      69.5 & 91.0 & 85.0 & 92.9 & 86.8 \\
    Temperature $1.0$ & Linear & $10^{-4}$ & 0.8 & 1.0 & \cmark & \cmark &
      73.0 & \textbf{92.8} & \textbf{89.4} & \textbf{94.0} & \textbf{89.7} \\
    MSE only & Linear & $10^{-4}$ & 0.8 & 0.1 & \cmark & -- &
      70.7 & 91.0 & 84.9 & 92.7 & 87.0 \\
    Cosine only & Linear & $10^{-4}$ & 0.8 & 0.1 & -- & \cmark &
      71.7 & 89.7 & 83.3 & 92.1 & 86.5 \\
    MLP+LN projector & MLP+LN & $10^{-4}$ & 0.8 & 0.1 & \cmark & \cmark &
      73.3 & 91.4 & 83.9 & 93.0 & 86.3 \\
    $\rho=1$ & Linear & $10^{-4}$ & 0.8 & 0.1 & \cmark & \cmark &
      73.2 & 92.4 & 86.5 & 93.9 & 88.3 \\
    Same-class ratio $0.5$ & Linear & $10^{-4}$ & 0.8 & 0.1 & \cmark & \cmark &
      73.3 & 92.6 & 87.1 & 93.9 & 88.9 \\
    Sem./inst. coordinates $256/512$ & Linear & $10^{-4}$ & 0.8 & 0.1 & \cmark & \cmark &
      72.2 & 92.3 & 86.6 & 93.9 & 88.7 \\
    Sem./inst. coordinates $512/256$ & Linear & $10^{-4}$ & 0.8 & 0.1 & \cmark & \cmark &
      \textbf{76.3} & 92.1 & 87.8 & 93.7 & 89.0 \\
    Combined: $512/256$, ratio $0.5$ & MLP+LN & $10^{-5}$ & 0.8 & 1.0 & \cmark & \cmark &
      69.9 & 91.3 & 86.5 & 92.6 & 87.1 \\
    \midrule
    \multicolumn{12}{l}{\textit{MINDI-L/16 projector ablation}} \\
    \mindirow Nominal MINDI-L/16 & Linear & $10^{-5}$ & 0.8 & 0.1 & \cmark & \cmark &
      78.4 & 92.8 & 88.1 & 94.5 & \textbf{90.4} \\
    MLP+LN projector & MLP+LN & $10^{-5}$ & 0.8 & 0.1 & \cmark & \cmark &
      \textbf{81.0} & \textbf{93.5} & \textbf{88.8} & \textbf{95.0} & \textbf{90.4} \\
    \bottomrule
  \end{tabular}}
\end{table*}

\paragraph{Cross-domain projector control.}
We also compare the ViT-L projectors on the unseen aerial-imagery domain using
the main paper's four-vehicle, 20-shot iSAID protocol~\cite{zamir2019isaid}.
Each episode selects 20 support tiles per category for small vehicle, large
vehicle, ship, and plane. A tile may contain multiple annotated instances.
Tiles of resolution $250\!\times\!250$ pixels are resized to the backbone's
input resolution, as in the main iSAID experiments.
Table~\ref{tab:isaid-projector-ablation} averages predicted-mask results over
ten support episodes with seeds 42--51. Instance metrics use oracle $K$ and
per-class $K$-means.

\begin{table*}[t]
  \centering
  \caption{\textbf{MINDI-L/16 projector ablation under the ten-episode iSAID
  20-shot protocol.} Sem. mIoU is averaged over the four evaluated vehicle
  categories. Predicted semantic masks use diagonal-Mahalanobis prototypes.
  ``T'' restricts instance evaluation to image/category groups containing
  same-category touching instances. Values are percentages;
  $\pm$ denotes a 95\% Student-$t$ confidence interval over the ten support
  episodes, reflecting support selection rather than training-seed variability.
  Oracle-mask results are episode invariant. Bold marks the best
  result in each column; ties at the reported precision are both highlighted.}
  \label{tab:isaid-projector-ablation}
  \setlength{\tabcolsep}{3.2pt}
  \renewcommand{\arraystretch}{1.05}
  \resizebox{\textwidth}{!}{%
  \begin{tabular}{@{}l cccc c cccc@{}}
    \toprule
    & \multicolumn{4}{c}{Oracle semantic masks} &
      \multicolumn{5}{c}{Predicted semantic masks} \\
    \cmidrule(lr){2-5}\cmidrule(lr){6-10}
    Representation & ARI & T-ARI & m-mIoU & T-mIoU & Sem. mIoU &
      ARI & T-ARI & m-mIoU & T-mIoU \\
    \midrule
    DINOv3-L/16~\cite{simeoni2025dinov3} &
      44.2 & 43.2 & 50.6 & 49.0 & $\mathbf{58.4\!\pm\!0.8}$ &
      $40.2\!\pm\!0.6$ & $39.9\!\pm\!0.5$ &
      $28.7\!\pm\!0.3$ & $28.7\!\pm\!0.4$ \\
    \mindirow \mindi{}-L/16, linear &
      75.2 & 73.7 & 76.1 & 74.5 & $46.8\!\pm\!1.4$ &
      $71.6\!\pm\!0.8$ & $71.5\!\pm\!0.8$ &
      $40.7\!\pm\!1.1$ & $41.5\!\pm\!1.1$ \\
    \mindirow \mindi{}-L/16, MLP+LN &
      \textbf{76.1} & \textbf{74.7} & \textbf{76.9} & \textbf{75.5} & $50.2\!\pm\!1.1$ &
      $\mathbf{73.4\!\pm\!0.7}$ & $\mathbf{73.2\!\pm\!0.7}$ &
      $\mathbf{43.0\!\pm\!0.8}$ & $\mathbf{43.8\!\pm\!0.8}$ \\
    \bottomrule
  \end{tabular}}
\end{table*}

The MLP+LN projector improves semantic mIoU and both oracle- and
predicted-mask instance metrics over its linear-projector counterpart. This
reproduces the Pascal VOC trend on an unseen domain without changing frozen
inference.

\subsection{Training dynamics and checkpoint sensitivity}
\label{sec:supp-epoch-sweep}

\begin{figure*}[t]
  \centering
  \includegraphics[width=0.8\textwidth]{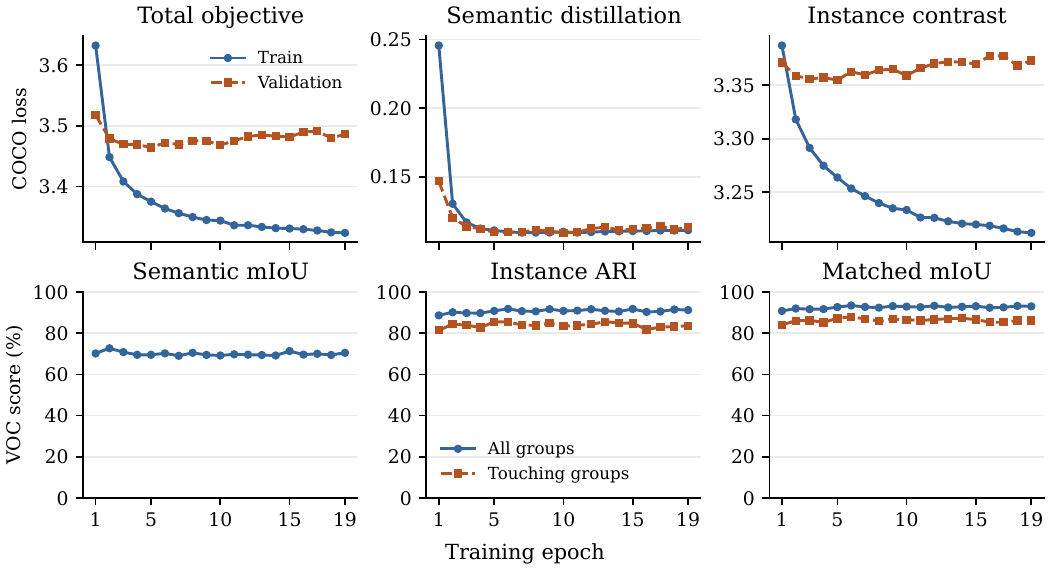}
  \caption{\textbf{COCO training dynamics and Pascal VOC transfer across MINDI-B/16 checkpoints.}
  The rows align by epoch. The top row shows epoch-averaged COCO training and
  validation losses on individual scales. The bottom row shows Pascal VOC
  validation scores on a common 0--100\% scale.
  We fit diagonal-Mahalanobis semantic prototypes separately for each checkpoint.
  Oracle-mask, oracle-$K$ per-class clustering is evaluated on the same 598
  multi-instance image/category groups, including 134 with touching instances.}
  \label{fig:supp-b16-epoch-dynamics}
\end{figure*}

We evaluate the nominal MINDI-B/16 run across all 19 archived checkpoints.
Semantic distillation improves smoothly on both COCO splits. Instance
contrastive training loss decreases early, while its validation curve remains
nearly flat, indicating rapid convergence without a late validation collapse
(Fig.~\ref{fig:supp-b16-epoch-dynamics}, top).

Pascal VOC semantic mIoU and instance ARI reach strong values within the first
few epochs and remain stable thereafter. Touching-group ARI is similarly
stable, with only modest variation across checkpoints. The best checkpoint
differs slightly across semantic, all-group, and touching-group probes, but no
metric shows a systematic late-training degradation
(Fig.~\ref{fig:supp-b16-epoch-dynamics}, bottom).

\subsection{Representation views across backbone families and scales}
\label{sec:supp-representation-views-all-scales}

The main paper reports a compact representation-design comparison using each
method's intended semantic and instance views.
Table~\ref{tab:representation-view-ablation-all-scales} provides the complete
full-vector and equal-half controls for DINOv2-B/14, DINOv3-B/16, and
DINOv3-L/16. The original, SupCon, and shared-objective halves serve as
coordinate controls, whereas MINDI's first and second halves are explicitly
optimized as semantic and instance spaces. Across backbone families and
scales, the designated MINDI halves consistently retain strong semantic
quality and expose substantially greater instance separability, supporting
the proposed explicit coordinate specialization as a robust representation design.

\begin{table*}[t]
  \centering
  \caption{\textbf{Representation-view ablation on the complete Pascal VOC validation
  split.} Semantic mIoU uses diagonal-Mahalanobis prototypes; ARI and T-ARI use
  oracle semantic masks, oracle-$K$, and per-class K-means. MINDI's first and
  second halves are its semantic and instance subspaces, respectively. Bold
  marks the best score within each backbone-scale block. $^\dagger$The
  two-backbone control combines the independently measured Original-full
  semantic result with the SupCon-full instance results and therefore requires
  two encoders and two forward passes.}
  \label{tab:representation-view-ablation-all-scales}
  \setlength{\tabcolsep}{5pt}
  \begin{tabular}{@{}llllrrr@{}}
    \toprule
    Family & Backbone & Method & View & Sem. mIoU & ARI & T-ARI \\
    \midrule
    DINOv2~\cite{oquab2024dinov2} & ViT-B/14 & Original & Full & \textbf{63.8} & 24.5 & 18.0 \\
    DINOv2~\cite{oquab2024dinov2} & ViT-B/14 & Original & First half & 61.8 & 21.5 & 16.6 \\
    DINOv2~\cite{oquab2024dinov2} & ViT-B/14 & Original & Second half & 62.4 & 28.3 & 21.2 \\
    \mindirow DINOv2 & ViT-B/14 & \mindi{} & Full & 55.1 & 74.8 & 70.8 \\
    \mindirow DINOv2 & ViT-B/14 & \mindi{} & Semantic half & 62.2 & 21.4 & 13.8 \\
    \mindirow DINOv2 & ViT-B/14 & \mindi{} & Instance half & 35.0 & \textbf{91.5} & \textbf{86.1} \\
    \midrule
    DINOv3~\cite{simeoni2025dinov3} & ViT-B/16 & Original & Full & 74.7 & 39.7 & 30.7 \\
    DINOv3~\cite{simeoni2025dinov3} & ViT-B/16 & Original & First half & \textbf{75.0} & 38.9 & 28.9 \\
    DINOv3~\cite{simeoni2025dinov3} & ViT-B/16 & Original & Second half & 70.3 & 39.5 & 28.5 \\
    DINOv3~\cite{simeoni2025dinov3} & ViT-B/16 & SupCon & Full & 29.0 & 90.7 & 84.4 \\
    DINOv3~\cite{simeoni2025dinov3} & ViT-B/16 & SupCon & First half & 28.6 & 89.8 & 83.3 \\
    DINOv3~\cite{simeoni2025dinov3} & ViT-B/16 & SupCon & Second half & 26.9 & \textbf{91.1} & 84.3 \\
    DINOv3~\cite{simeoni2025dinov3} & ViT-B/16 & Shared KD+SupCon & Full & 52.3 & 90.1 & 84.7 \\
    DINOv3~\cite{simeoni2025dinov3} & ViT-B/16 & Shared KD+SupCon & First half & 46.3 & 88.5 & 83.8 \\
    DINOv3~\cite{simeoni2025dinov3} & ViT-B/16 & Shared KD+SupCon & Second half & 46.6 & 90.8 & 84.9 \\
    \mindirow DINOv3 & ViT-B/16 & \mindi{} & Full & 62.9 & 84.4 & 80.6 \\
    \mindirow DINOv3 & ViT-B/16 & \mindi{} & Semantic half & \textbf{69.5} & 47.4 & 34.5 \\
    \mindirow DINOv3 & ViT-B/16 & \mindi{} & Instance half & 41.9 & 90.8 & \textbf{85.5} \\
    DINOv3~\cite{simeoni2025dinov3} & ViT-B/16 & Two-backbone control$^\dagger$ & Orig./SupCon full & 74.7 & 90.7 & 84.4 \\
    \midrule
    DINOv3~\cite{simeoni2025dinov3} & ViT-L/16 & Original & Full & 75.8 & 32.0 & 22.9 \\
    DINOv3~\cite{simeoni2025dinov3} & ViT-L/16 & Original & First half & 72.0 & 33.4 & 26.3 \\
    DINOv3~\cite{simeoni2025dinov3} & ViT-L/16 & Original & Second half & 70.9 & 30.1 & 23.9 \\
    \mindirow DINOv3 & ViT-L/16 & \mindi{} & Full & 62.6 & 88.6 & 84.8 \\
    \mindirow DINOv3 & ViT-L/16 & \mindi{} & Semantic half & \textbf{78.4} & 44.6 & 33.1 \\
    \mindirow DINOv3 & ViT-L/16 & \mindi{} & Instance half & 32.7 & \textbf{92.8} & \textbf{88.1} \\
    \bottomrule
  \end{tabular}
\end{table*}

\subsection{Automatic instance-count selection}
\label{sec:supp-k-selection}

We study automatic instance-count selection in two complementary settings.
Pascal VOC enables a broad comparison across semantic-mask sources, clustering
scopes, and scene complexities, while Cityscapes measures the resulting effect
on downstream panoptic segmentation. Within each setting, all selectors reuse
shared candidate $K$-means partitions.

\subsubsection{Pascal VOC selector analysis}
\label{sec:supp-k-selection-pascal}

\paragraph{Experimental setting.}
We compare two semantic supports and two clustering scopes. Oracle masks isolate
count selection, while diagonal-Mahalanobis masks provide predicted support.
Per-class clustering estimates one count per category region; global clustering
uses all foreground patches. Every selector reuses the same single-initialization
$K$-means bank for $K\in\{2,\ldots,\min(50,N_F)\}$, where $N_F$ is foreground
support size. Undefined index values are omitted.

\begin{table*}[t]
  \centering
  \caption{\textbf{Complete Pascal VOC automatic count-selection ablation.}
  Exact and $\pm1$ denote exact-count and within-one accuracy; ARI and m-mIoU
  evaluate the selected partition. Per-class errors are computed per
  image/category group and global errors per image. Oracle-$K$ execution rows
  record infeasible predicted supports as zero clusters and average partition
  metrics over feasible groups. Predicted semantic masks use
  diagonal-Mahalanobis prototypes.}
  \label{tab:pascal-k-selection-complete}
  \setlength{\tabcolsep}{3.0pt}
  \resizebox{\textwidth}{!}{%
  \begin{tabular}{@{}lllrrrrrrrr@{}}
    \toprule
    Semantic mask & Scope & Selector & MAE $\downarrow$ & RMSE $\downarrow$ & Bias &
    \%Err $\downarrow$ & Exact $\uparrow$ & $\pm1$ $\uparrow$ &
    ARI $\uparrow$ & m-mIoU $\uparrow$ \\
    \midrule
    Oracle & Per class & WCSS L-elbow~\cite{salvador2004determining} & 5.29 & 6.87 & 5.18 & 252.1 & 12.4 & 34.3 & 44.7 & 36.4 \\
     & & WCSS Kneedle~\cite{satopaa2011finding} & 5.58 & 7.18 & 5.50 & 265.6 & 19.6 & 30.9 & 44.5 & 37.3 \\
     & & Calinski--Harabasz~\cite{calinski1974dendrite} & 2.75 & 8.85 & 2.65 & 90.3 & 65.6 & 81.9 & 82.7 & 79.9 \\
     & & Davies--Bouldin~\cite{davies1979cluster} & 4.18 & 12.19 & 4.03 & 170.8 & 71.1 & 83.9 & 82.5 & 80.4 \\
     & & Oracle $K$ execution & 0.00 & 0.00 & 0.00 & 0.0 & 100.0 & 100.0 & 91.6 & 93.1 \\
    \addlinespace[2pt]
    Oracle & Global foreground & WCSS L-elbow~\cite{salvador2004determining} & 4.91 & 6.70 & 4.61 & 224.8 & 15.2 & 39.3 & 48.4 & 42.5 \\
     & & WCSS Kneedle~\cite{satopaa2011finding} & 5.16 & 6.90 & 4.97 & 235.2 & 20.3 & 34.8 & 47.4 & 42.5 \\
     & & Calinski--Harabasz~\cite{calinski1974dendrite} & 1.17 & 3.86 & 0.90 & 31.1 & 63.3 & 83.0 & 84.8 & 81.9 \\
     & & Davies--Bouldin~\cite{davies1979cluster} & 1.69 & 7.11 & 1.15 & 66.3 & 70.9 & 87.9 & 88.6 & 84.8 \\
     & & Oracle $K$ execution & 0.00 & 0.00 & 0.00 & 0.0 & 100.0 & 100.0 & 87.9 & 89.7 \\
    \addlinespace[2pt]
    Predicted & Per class & WCSS L-elbow~\cite{salvador2004determining} & 5.64 & 7.11 & 4.93 & 255.8 & 7.5 & 25.3 & 39.4 & 19.0 \\
     & & WCSS Kneedle~\cite{satopaa2011finding} & 5.87 & 7.31 & 5.22 & 266.2 & 12.2 & 21.7 & 39.1 & 19.2 \\
     & & Calinski--Harabasz~\cite{calinski1974dendrite} & 2.45 & 7.55 & 1.57 & 82.6 & 53.8 & 73.2 & 73.6 & 46.4 \\
     & & Davies--Bouldin~\cite{davies1979cluster} & 6.45 & 15.54 & 5.54 & 269.8 & 52.7 & 68.7 & 73.3 & 45.5 \\
     & & Oracle $K$ execution & 0.25 & 0.97 & -0.25 & 8.4 & 91.6 & 91.6 & 74.5 & 50.6 \\
    \addlinespace[2pt]
    Predicted & Global foreground & WCSS L-elbow~\cite{salvador2004determining} & 5.24 & 6.81 & 4.73 & 226.5 & 9.8 & 29.7 & 46.6 & 25.1 \\
     & & WCSS Kneedle~\cite{satopaa2011finding} & 5.55 & 7.01 & 5.14 & 238.1 & 11.2 & 24.2 & 44.7 & 24.2 \\
     & & Calinski--Harabasz~\cite{calinski1974dendrite} & 1.84 & 5.10 & 0.93 & 49.0 & 49.8 & 71.2 & 79.2 & 49.7 \\
     & & Davies--Bouldin~\cite{davies1979cluster} & 4.80 & 12.99 & 3.73 & 184.4 & 49.8 & 71.4 & 82.1 & 50.8 \\
     & & Oracle $K$ execution & 0.04 & 0.37 & -0.04 & 1.5 & 98.5 & 98.5 & 75.6 & 54.6 \\
    \bottomrule
  \end{tabular}}
\end{table*}

\begin{figure*}[t]
  \centering
  \includegraphics[width=\textwidth]{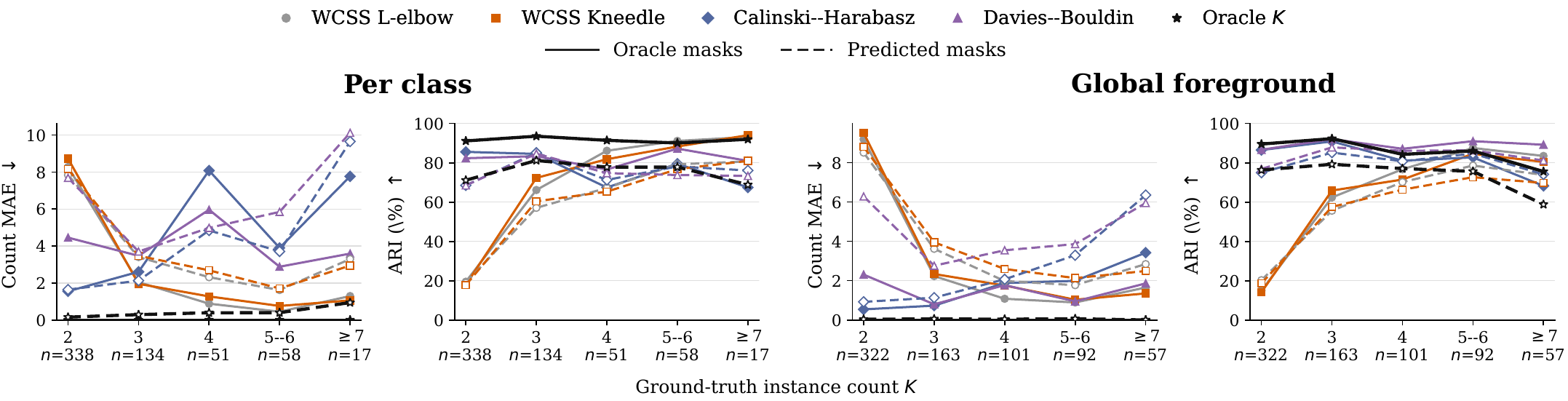}
  \caption{\textbf{Automatic count selection by ground-truth $K$.} Panels show
  count MAE and ARI for per-class and global-foreground clustering. Solid and
  dashed curves use oracle and predicted semantic masks. For bins
  $2,3,4,5$--$6,{\geq}7$, per-class group counts are $338,134,51,58,17$ and
  global counts are $322,163,101,92,57$. Oracle-$K$ curves provide execution
  references under each support.}
  \label{fig:supp-k-selection-by-gt-k}
\end{figure*}

\begin{figure}[!tbp]
  \centering
  \includegraphics[width=\columnwidth]{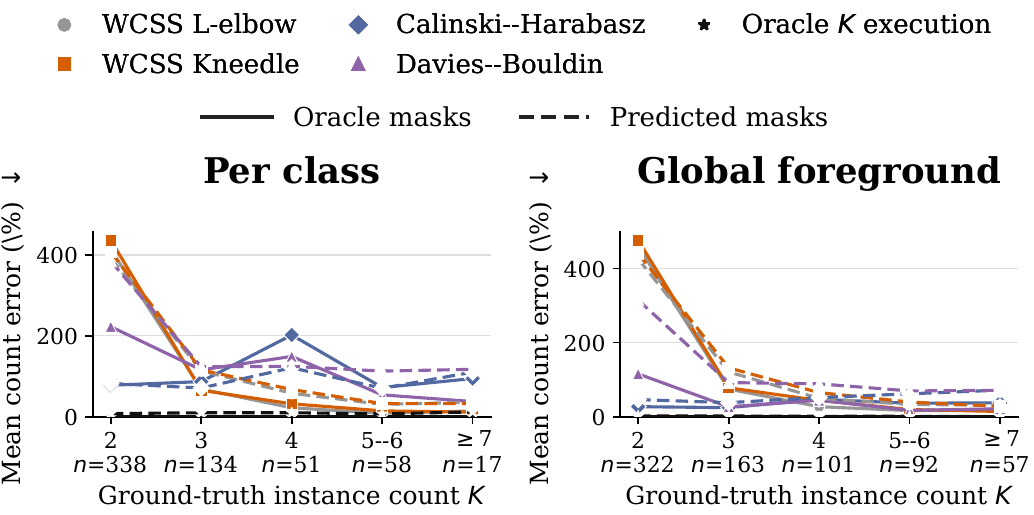}
  \caption{\textbf{Mean percentage count error by ground-truth $K$.} Error is
  averaged per group as $100|\hat K-K|/K$. Columns show per-class and global
  clustering; solid and dashed curves use oracle and predicted masks. The
  normalization exposes relative over-segmentation at small $K$.}
  \label{fig:supp-k-percent-error-by-gt-k}
\end{figure}

\paragraph{Results.}
Table~\ref{tab:pascal-k-selection-complete} reports the aggregate comparison,
while Figs.~\ref{fig:supp-k-selection-by-gt-k} and
\ref{fig:supp-k-percent-error-by-gt-k} resolve performance by ground-truth
instance count. Calinski--Harabasz gives the lowest count MAE in all four settings.
Davies--Bouldin can yield higher ARI or exact-count accuracy but has heavier
error tails, showing that partition quality under noisy support need not track
count accuracy.

Calinski--Harabasz is most reliable in the dominant $K=2$ and $K=3$ regimes,
but no selector dominates the sparse high-$K$ tail. Davies--Bouldin often
preserves ARI while overestimating $K$, reinforcing count error rather than
partition score as the relevant selection criterion.

\begin{table}[!tbp]
  \centering
  \caption{\textbf{MINDI-L/16 automatic count selection on Cityscapes.}
  PC and GF denote per-class and global-foreground clustering. The four GF
  selectors reuse one candidate $K$-means bank per image and semantic support.
  Count errors use the retained patch-level instance count; oracle-$K$ errors
  are undefined by construction. All numeric entries are measured.}
  \label{tab:cityscapes-count-selection-supp}
  \setlength{\tabcolsep}{2.3pt}
  \resizebox{\columnwidth}{!}{%
  \begin{tabular}{@{}llrrrrr@{}}
    \toprule
    Semantic mask & Count & PQ & PQ$_\mathrm{Th}$ & MAE & \%Err & Bias \\
    \midrule
    Oracle & Oracle $K$ & 94.7 & 87.4 & -- & -- & -- \\
    Oracle & PC dispersion L-method & 72.3 & 34.2 & 2.51 & 162.3 & $+2.13$ \\
    Oracle & GF dispersion L-method & 85.6 & 65.7 & 2.14 & 31.3 & $+0.20$ \\
    Oracle & GF WCSS L-elbow & 83.5 & 60.9 & 3.96 & 43.8 & $-3.23$ \\
    Oracle & GF WCSS Kneedle & 85.0 & 64.3 & 3.51 & 41.0 & $-2.68$ \\
    Oracle & GF Calinski--Harabasz & 79.5 & 51.2 & 7.38 & 81.5 & $+5.83$ \\
    Oracle & GF Davies--Bouldin & 81.6 & 56.3 & 6.09 & 94.7 & $+3.15$ \\
    \midrule
    Predicted & Oracle $K$ & 50.9 & 48.5 & -- & -- & -- \\
    Predicted & PC dispersion L-method & 38.4 & 18.9 & 3.11 & 185.3 & $+2.30$ \\
    Predicted & GF dispersion L-method & 50.3 & 47.1 & 2.43 & 36.3 & $-0.02$ \\
    Predicted & GF WCSS L-elbow & 49.2 & 44.5 & 4.16 & 46.6 & $-3.29$ \\
    Predicted & GF WCSS Kneedle & 49.8 & 45.9 & 3.86 & 46.2 & $-2.80$ \\
    Predicted & GF Calinski--Harabasz & 45.5 & 35.6 & 7.68 & 92.8 & $+5.50$ \\
    Predicted & GF Davies--Bouldin & 47.9 & 41.4 & 6.46 & 95.9 & $+2.64$ \\
    \bottomrule
  \end{tabular}}
\end{table}

\begin{table}[!tbp]
  \centering
  \caption{\textbf{Crowded ReCoDe Waste test-set detection and diagnostics.}
  MINDI-L/16 uses the challenge's 10-shot training split. Grounding DINO-B is zero-shot. ``Pred.''
  denotes predicted foreground; ``GT boxes'' denotes their union as foreground
  support. Auto. uses validation-selected WCSS Kneedle. Oracle rows are
  privileged controls. Density strata use the maximum same-category
  ground-truth count; parentheses give image counts. Values are COCO box
  percentages. Bold denotes the better deployable method or the best
  privileged control.}
  \label{tab:supp-rf20-crowded-comparison}
  \setlength{\tabcolsep}{2.7pt}
  \resizebox{\columnwidth}{!}{%
  \begin{tabular}{@{}lrrrr@{}}
    \toprule
    \multicolumn{5}{c}{Overall comparison and controls} \\
    \cmidrule(lr){1-5}
    Setting & AP & AP$_{50}$ & AP$_{75}$ & AR$_{100}$ \\
    \midrule
    Grounding DINO-B~\cite{liu2024groundingdino}, zero-shot &
      6.47 & 7.81 & 7.12 & 14.72 \\
    \mindirow \mindi{}-L/16, pred., auto. &
      \textbf{9.95} & \textbf{16.16} & \textbf{10.18} & \textbf{15.87} \\
    \midrule
    \mindirow \mindi{}-L/16, pred., oracle $K$ &
      4.30 & 9.51 & 3.57 & 18.09 \\
    \mindirow \mindi{}-L/16, GT boxes, auto. &
      10.35 & 15.39 & 10.48 & 16.22 \\
    \mindirow \mindi{}-L/16, GT boxes, oracle $K$ &
      \textbf{12.45} & \textbf{19.89} & \textbf{12.79} & \textbf{27.72} \\
    \midrule
    \multicolumn{5}{c}{AP by same-category instance count} \\
    \cmidrule(lr){1-5}
    Method & All & 5--14 (82) & 15--20 (88) & $\geq$21 (81) \\
    \midrule
    Grounding DINO-B~\cite{liu2024groundingdino} &
      6.47 & 6.41 & 8.97 & 5.42 \\
    \mindirow \mindi{}-L/16 &
      \textbf{9.95} & \textbf{11.60} & \textbf{10.70} & \textbf{9.11} \\
    \bottomrule
  \end{tabular}}
\end{table}

\subsubsection{Cityscapes panoptic count selection}
\label{sec:supp-cityscapes-k-selection}

\paragraph{Experimental setting.}
As in the main experiments, we report panoptic quality, denoted PQ, over all categories, with
PQ$_\mathrm{Th}$ and PQ$_\mathrm{St}$ restricted to \emph{thing} and
\emph{stuff} categories, respectively.
\emph{Thing} categories comprise countable objects such as cars and pedestrians,
while \emph{stuff} categories describe regions such as roads and sky.
For every automatic Cityscapes experiment, the candidate bank spans
$K\in\{2,\ldots,\min(50,N_F)\}$, where $N_F$ is the number of foreground
patches in the image or predicted class region. We use $K=1$ when fewer than
two foreground patches are available. Positive bias indicates over-counting
and negative bias indicates under-counting; \%Err is the mean of
$100|\hat K-K|/K$. Per-class (PC) statistics are computed per image/category group,
whereas global-foreground (GF) statistics are computed per image and are therefore not directly
comparable. We evaluate global-foreground count selection with both oracle and
predicted Mahalanobis semantic masks.
WCSS L-elbow~\cite{salvador2004determining},
WCSS Kneedle~\cite{satopaa2011finding},
Calinski--Harabasz~\cite{calinski1974dendrite}, and
Davies--Bouldin~\cite{davies1979cluster} all score the same candidate
$K$-means partitions for
$K\in\{2,\ldots,\min(50,N_F)\}$; thus differences arise only from count
selection rather than clustering initialization or backbone inference.

\paragraph{Results.}
Table~\ref{tab:cityscapes-count-selection-supp} reports the corresponding
count and panoptic-segmentation results. Among the four global-foreground
selectors evaluated on the shared candidate bank, WCSS Kneedle achieves the
highest PQ with oracle and predicted semantic masks, at 85.0 and 49.8,
respectively. The global-foreground dispersion L-method reaches 85.6 and 50.3
PQ, respectively, outperforming its per-class counterpart under both mask
settings. The remaining gap to oracle semantic
support suggests that semantic-mask quality, rather than count selection alone,
is the main limitation under fully predicted inference.

\subsection{Crowded fine-grained object detection application}
\label{sec:supp-rf20-crowded}

\paragraph{Experimental setting.}
We select ReCoDe Waste from RF20-VL~\cite{robicheaux2025rf100vl} as a concrete
challenge with many nearby instances from six visually related material
categories. The challenge's few-shot training split provides 10 annotated
boxes per class, totaling 60 instances across 25 images. MINDI-L/16 uses
these boxes to label high-purity patches for its diagonal-Mahalanobis prototypes. The
predicted global foreground is clustered and converted to boxes without query
annotation or gradient-based adaptation. We also include zero-shot Grounding
DINO-B~\cite{liu2024groundingdino} as a reference using category-name prompts.
Note that this result provides context from a widely used detector rather than a
protocol-matched head-to-head comparison, since the methods use different
supervision and inference mechanisms. All inference settings are selected on
validation and frozen for test.

\paragraph{Results.}
Table~\ref{tab:supp-rf20-crowded-comparison} shows that MINDI outperforms
Grounding DINO on ReCoDe Waste by 3.48 AP and leads in all
three density strata by 5.19, 1.73, and 3.69 AP, respectively.  This consistency
demonstrates direct use of its instance geometry for crowded multi-category
detection outside the COCO supervision taxonomy, without a fitted detection
head.  Privileged controls show that improved foreground support and instance
counts are complementary.  Oracle $K$ alone can lower AP under imperfect
support, confirming that exact count is not an AP ceiling when foreground
errors remain.

\subsection{Expanded qualitative analysis}
\label{sec:supp-expanded-qualitative}

\begin{figure}[!tbp]
  \centering
  \includegraphics[width=\columnwidth]{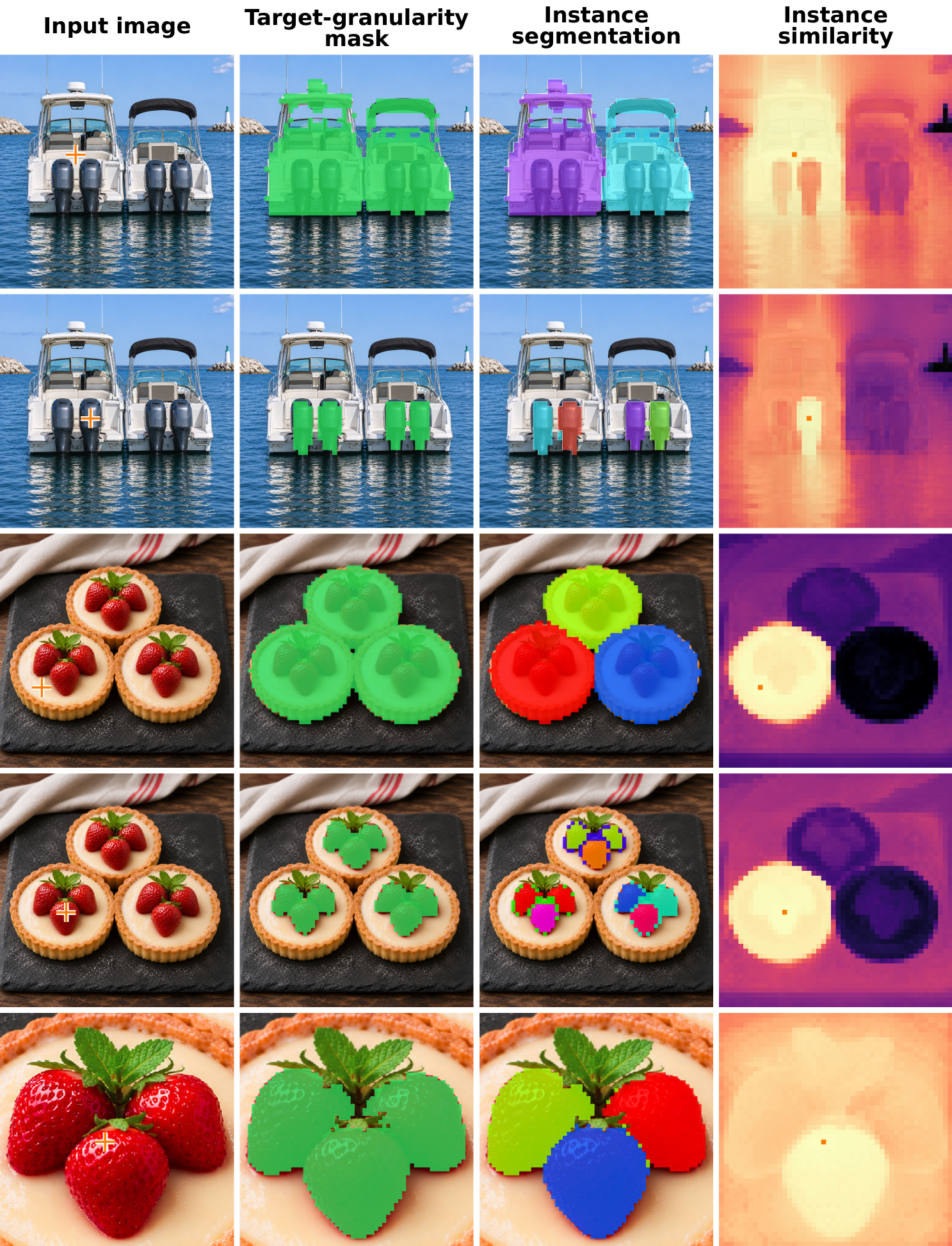}
  \caption{\textbf{Qualitative analysis of instance granularity.} Columns show
  the synthetic input image, a prototype-based foreground mask, $K$-means instance clustering
  within that mask, and cosine similarity in the MINDI instance space to the
  reference patch marked by a cross. For this granularity analysis, foreground
  masks are selected for the desired granularity and the cluster count $K$ is
  specified manually. The first two rows query boats and motors in the same image; the
  third and fourth rows query tartlets and strawberries in the same image; the
  fifth shows strawberries in a close-up of the left tartlet.}
  \label{fig:instance-granularity}
\end{figure}

\paragraph{Instance granularity.}
MINDI separates dominant objects well in these examples, as illustrated by the
boats and tartlets in the first and third rows of
Fig.~\ref{fig:instance-granularity}.  It also resolves finer components, such
as the motors in the second row, when they have sufficient patch support and
clear visual boundaries.  In contrast, the strawberries embedded within
tartlets appear less separable in the fourth row, whereas their separation
improves in the close-up fifth row.  This suggests that our model, trained
contrastively on COCO with a focus on macroscopic objects, may sometimes
prioritize higher-level objects when multiple granularities coexist.

\begin{figure*}[p]
  \centering
  \includegraphics[width=0.93\textwidth]{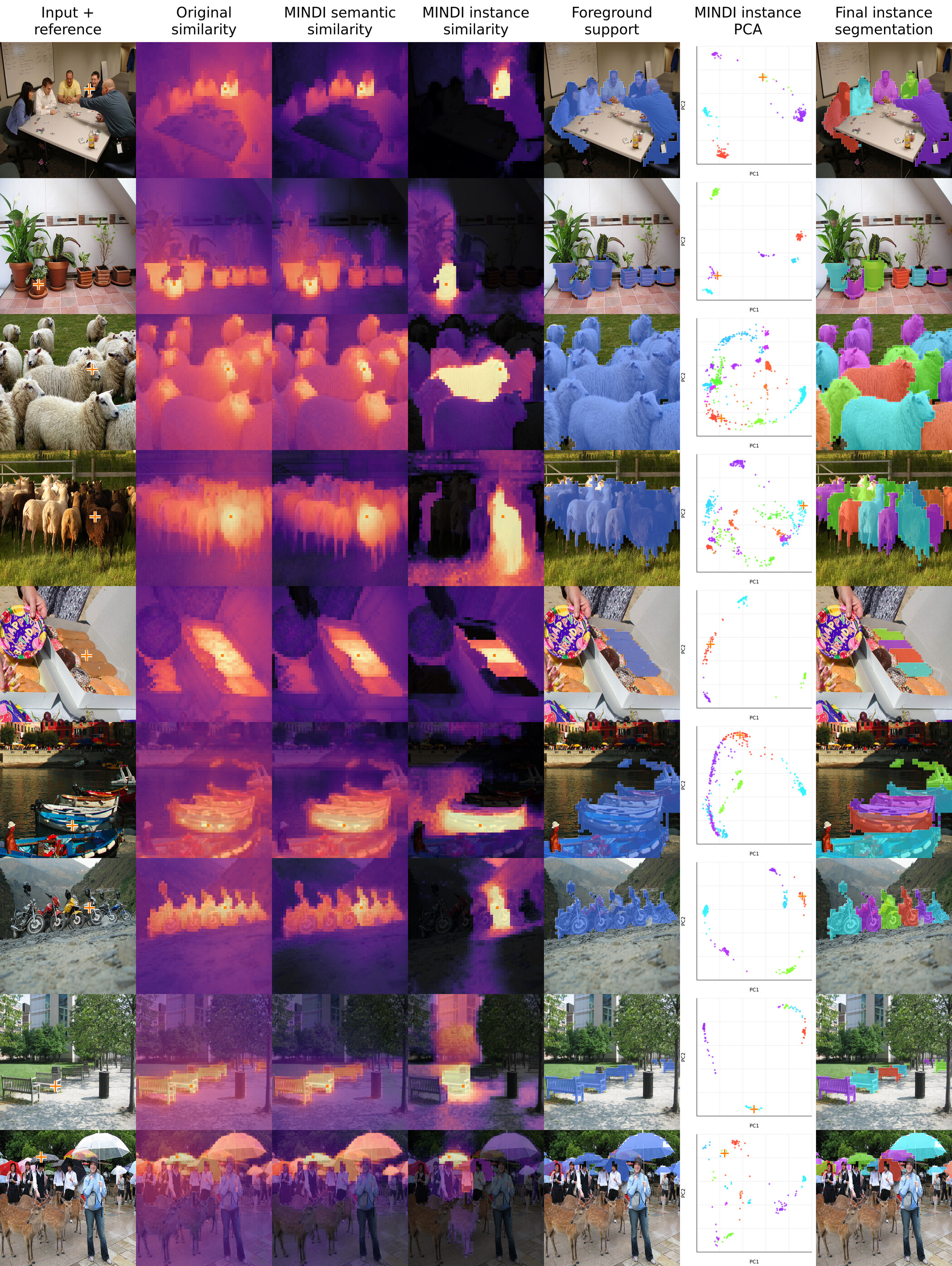}
  \caption{\textbf{Frozen-feature qualitative analysis on COCO categories.}
  All nine rows depict categories annotated in COCO.
  The orange crosshair marks the single reference patch; its arms are enlarged
  only for visibility and do not indicate multi-patch pooling. The orange
  $+$ in PCA marks the same query whenever it lies inside the foreground mask.}
  \label{fig:supp-qualitative-1}
\end{figure*}

\begin{figure*}[p]
  \centering
  \includegraphics[width=0.98\textwidth]{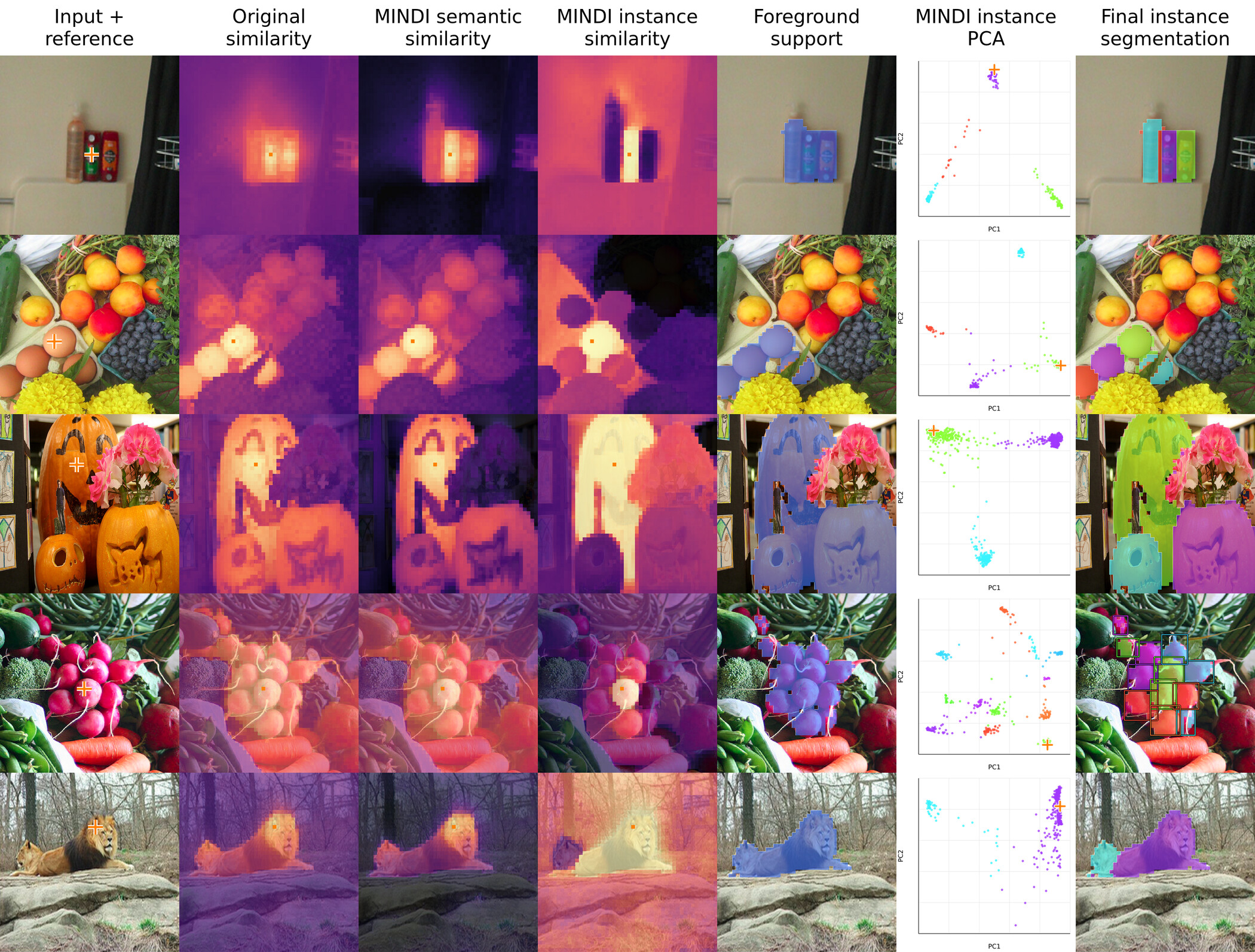}
  \caption{\textbf{Frozen-feature qualitative analysis on unseen categories.}
  The five rows show shampoo, egg, pumpkin, radish, and lion, which are
  outside the MINDI supervision taxonomy.}
  \label{fig:supp-qualitative-2}
\end{figure*}

\begin{figure*}[p]
  \centering
  \includegraphics[width=0.98\textwidth]{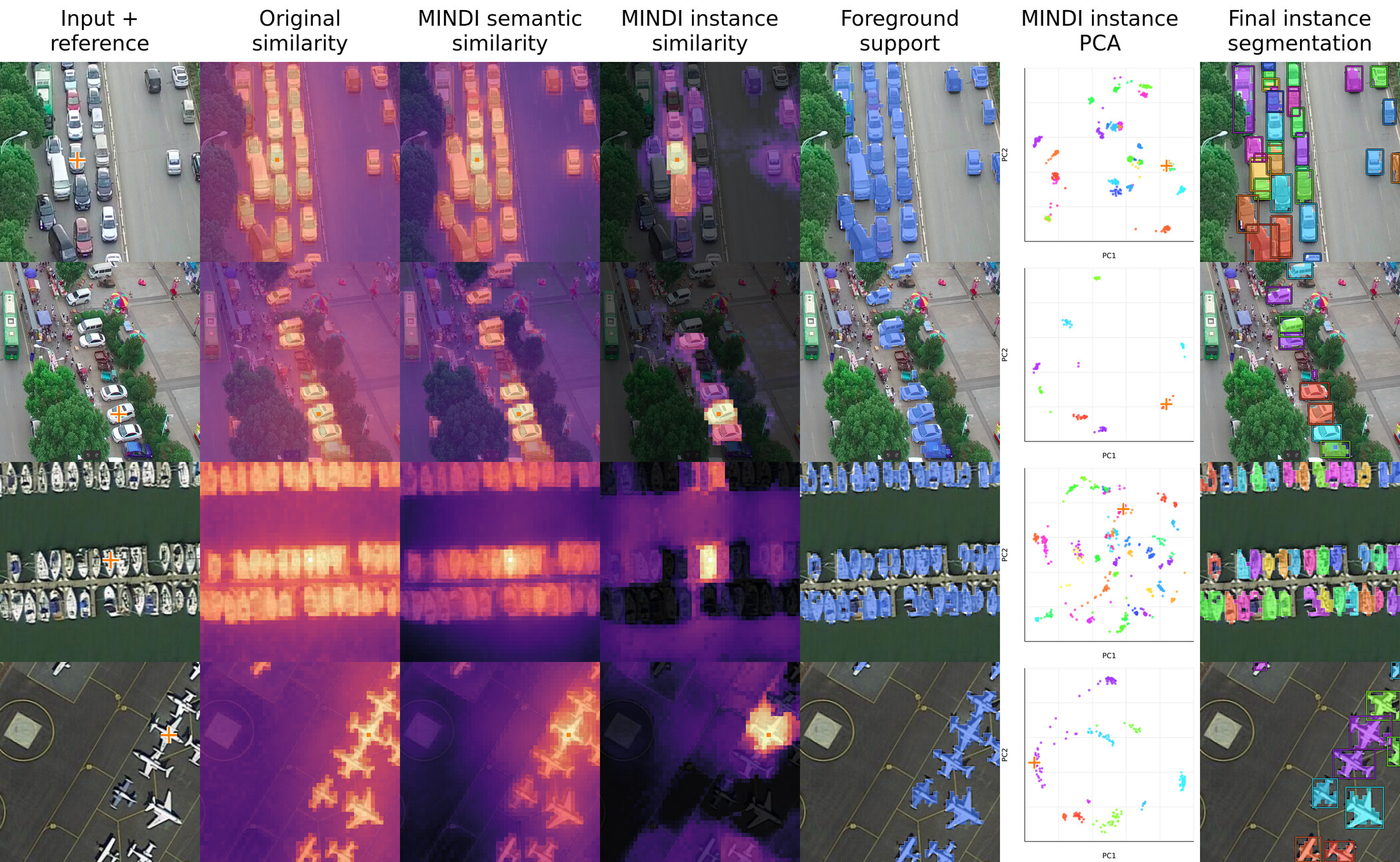}
  \caption{\textbf{Frozen-feature qualitative analysis in unseen aerial
  domains.} The four rows show car, car, boat, and airplane in the ordering
  used by the main-paper gallery. These categories occur in COCO, while the
  aerial domains are unseen during MINDI training.}
  \label{fig:supp-qualitative-3}
\end{figure*}

\paragraph{Additional qualitative examples.}
Figures~\ref{fig:supp-qualitative-1}--\ref{fig:supp-qualitative-3} expand the
main-paper qualitative analysis to additional exported examples. Each row uses one
input and a common reference patch. We show similarity in the original
DINOv3-B/16 representation, the semantic and instance coordinates of
MINDI-B/16, the resulting foreground support, the PCA projection of foreground
instance features, and the final clustering. The foreground-support column is
a mask learned from annotated patches using our prototype-based procedure.
Reading rows sequentially across pages, rows 1--9 depict person, potted plant,
two sheep scenes, donuts, boat, motorcycle, bench, and umbrella, all categories
annotated in COCO. Rows 10--14 show shampoo, egg, pumpkin, radish, and lion,
which are outside the MINDI supervision taxonomy. Rows 15--18 return to COCO categories, but in unseen
aerial domains; they follow the main figure's car, car, boat, and airplane
order. Every displayed count is estimated automatically.

\subsection{Discussion, limitations, and perspectives}
\label{sec:supp-discussion-perspectives}

We summarize the main limitations and opportunities as follows.
\begin{itemize}
  \item \textbf{Scope of the contribution.}
  MINDI improves same-category instance geometry while retaining semantic
  information in one fixed-width output. Decoder-free probes show that this
  structure is directly usable. We employ established prototypes, $K$-means,
  and validity indices as transparent probes of representation utility, not as
  new segmentation algorithms.

  \item \textbf{Count estimation.}
  Fully predicted experiments show that the learned instance geometry can be
  used without oracle counts. However, automatic count estimation can be a
  bottleneck in some applications; Our current selectors compute an independent
  $K$-means partition for every candidate $K$, making
  broad searches expensive. Direct count estimators or hierarchical clustering
  methods that reuse intermediate partitions could substantially reduce this
  cost.
  %

  \item \textbf{Instance granularity.}
  The examples in Fig.~\ref{fig:instance-granularity} show that MINDI can
  distinguish objects at different levels, such as boats and their motors,
  when the foreground support is selected accordingly. However, the instance
  representation itself is not explicitly conditioned on the desired
  granularity, and fine components can remain associated with their containing
  object. An interesting direction is to condition instance representations or
  grouping on a user-specified granularity, enabling the same image to be
  segmented into whole objects or their constituent parts.

  \item \textbf{Dual semantic-instance visual foundation representations.}
  The present MINDI models already provide a dual semantic-instance
  alternative to predominantly semantic visual foundation representations
  \cite{oquab2024dinov2,simeoni2025dinov3,cao2026tipsv2}.
  Starting from strong backbones such as
  DINOv3~\cite{simeoni2025dinov3}, MINDI retains substantial
  semantic utility while making category-agnostic instance structure directly
  accessible. Training on a broader range of instance-annotated datasets, or
  developing self-supervised objectives that exploit unlabeled data at scale,
  could further strengthen generalization across categories and domains.
\end{itemize}

\section*{LLM Usage Statement}
OpenAI Codex was used to assist with language editing, LaTeX and plotting-code revisions, figure layout, and manuscript consistency checks.
ChatGPT's image generator was used to create the boat and tartlet input images in supplementary
Fig.~\ref{fig:instance-granularity} to test grouping of whole objects and their
parts. MINDI produced the foreground masks, instance clusters, and similarity maps.
The authors reviewed and validated all resulting text, code, figures, citations, and scientific claims and remain fully responsible for the submitted work.

\clearpage

%


\end{document}